\documentclass[letterpaper]{article} % DO NOT CHANGE THIS
\usepackage[ccby]{aaai2027}  % DO NOT CHANGE THIS
\usepackage[hyphens]{url}  % DO NOT CHANGE THIS
\usepackage{graphicx} % DO NOT CHANGE THIS
\usepackage{natbib}  % DO NOT CHANGE THIS AND DO NOT ADD ANY OPTIONS TO IT
\usepackage{caption} % DO NOT CHANGE THIS AND DO NOT ADD ANY OPTIONS TO IT
\usepackage{amssymb}

\usepackage{booktabs}
\usepackage{amsmath}
\usepackage{multirow}
\usepackage{array}
\usepackage{tabularx}
\newcolumntype{C}[1]{>{\centering\arraybackslash}m{#1}}
\newcolumntype{L}[1]{>{\raggedright\arraybackslash}m{#1}}

\title{Sketch First, Details Later: Reliability-Guided Self-Supervised Cross-View Geo-Localization}
\author{
    Hongrui Yin\textsuperscript{\rm 1}\equalcontrib,
    Hongyang Zhang\textsuperscript{\rm 1}\equalcontrib,
    Ziyi Wang\textsuperscript{\rm 1},
    Man On Pun\textsuperscript{\rm 1}\corresponding
}
\affiliations {
    \textsuperscript{\rm 1}School of Science and Engineering, The Chinese University of Hong Kong (Shenzhen)\\
    hongruiyin@link.cuhk.edu.cn, 
    simonpun@cuhk.edu.cn
}

\begin{document}

\maketitle

\begin{abstract}
Self-supervised cross-view geo-localization aims to learn cross-view representations without using paired training data. Existing synthesis-assisted methods leverage a synthetic view to initialize cross-view correspondence and further train on real images with self-supervised or semi-supervised approaches. However, the inconsistent reliability within synthetic views is overlooked. While the spatial layout of roads and buildings is relatively stable, local appearance is often distorted by synthesizer-induced artifacts. The direct use of synthetic views introduces noisy supervision, which biases the initial representation and reduces the quality of subsequent pair mining. To address this, we propose RSGeo, a reliability-guided self-supervised framework with two training stages. Firstly, Structure-Centric Training captures reliable coarse spatial structures in synthetic views, and discriminative and view-consistent regions in panoramas, providing structure-centric cross-view representations. Furthermore, Progressive Discriminant Learning gradually expands the panorama-satellite pair training set while alleviating noisy supervision from incorrect pairs, allowing the model to learn fine-grained discriminative features from real satellite images. Experiments on CVUSA and CVACT show that RSGeo outperforms existing self-supervised methods and demonstrates stronger generalization ability.

\end{abstract}


\section{Introduction}

Cross-view geo-localization (CVGL) aims to localize a ground-view query by retrieving its corresponding satellite image from a geo-referenced database~\cite{6618964,r74}. It provides an alternative when GPS signals are unreliable or unavailable~\cite{zhu2023simpleeffectivegeneralnew}, with applications in autonomous navigation~\cite{li2019crossviewpolicylearningstreet} and augmented reality~\cite{Mithun_2023}. Most existing methods adopt supervised learning and learn cross-view representations with paired panorama-satellite images~\cite{cvm-net}. Although these methods achieve strong retrieval performance~\cite{zhang2024geodtrgenericcrossviewgeolocalization,huangCvcitiesAdvancingCrossview2024}, collecting accurate paired data at a large scale is expensive~\cite{zhu2021vigorcrossviewimagegeolocalization}. This limitation motivates self-supervised CVGL, which learns cross-view representations from unpaired panoramas and satellite images.

\begin{figure}[t]
    \centering
    \includegraphics[width=0.98\columnwidth]{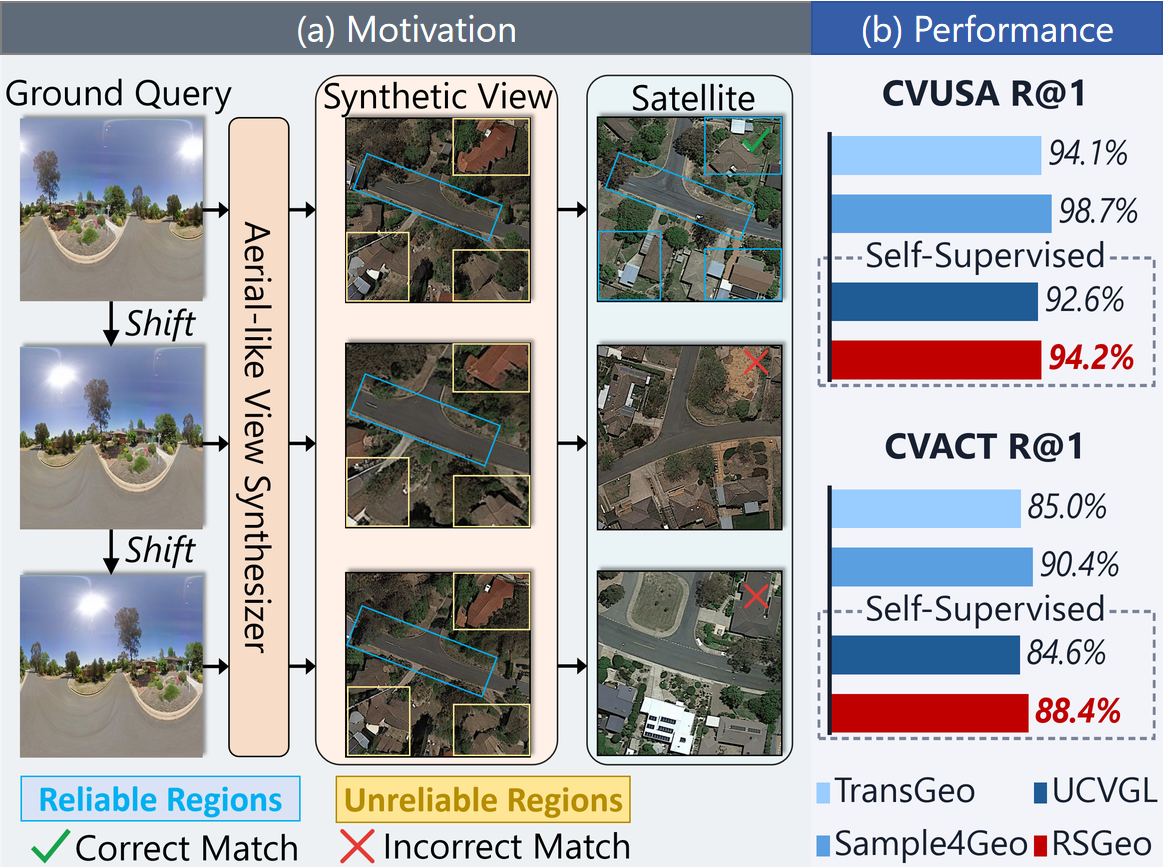}
    \caption{Motivation of RSGeo. (a) Synthetic views of cyclically shifted panoramas preserve similar coarse spatial structures but differ in local appearance, leading to different retrieval results. (b) Our proposed method, RSGeo, outperforms the existing state-of-the-art self-supervised method and remains competitive against supervised methods.}
    \label{figure1}
\end{figure}

Ground and satellite images differ greatly in object scale, visual appearance, and geometric structure~\cite{zhang2023crossviewgeolocalizationlearningdisentangled, wang2026feature}. Learning a shared cross-view feature space without paired correspondences is therefore challenging~\cite{pmlr-v306-zhang26gg}. Beyond appearance similarity, semantic identity alignment~\cite{xu2026beyond} and fine-grained visual disambiguation~\cite{wu2026vissearch} remain important challenges in visual retrieval. In CVGL, these challenges concern identifying the same location across views. Existing self-supervised methods generally follow two directions. First, direct approaches estimate and refine cross-view correspondences through progressive pseudo-labeling and elastic matching~\cite{10.1145/3805622.3810598,wang2026steamstableselftrainingelastic}. Alternatively, synthesis-assisted approaches reduce the view gap with synthetic views before learning from mined ground-satellite pairs~\cite{ye2025leveragingbevparadigmgroundtoaerial,yeCrossviewImageGeolocalization2025}.

Recent work has demonstrated the effectiveness of synthesis-assisted self-supervised CVGL~\cite{liUnleashingUnlabeledData2024,10.1609/aaai.v38i7.28554}. However, these methods still suffer from limited performance due to two factors. First, they often use synthetic views directly as supervision signals without considering the reliability of synthesized images. To analyze the regional reliability of synthetic views, we apply extra data augmentations (i.e., cyclic shift) to one panorama and generate synthetic views of all variants through the same synthesizer in Fig.~\ref{figure1} (a). The synthetic views visually preserve stable road structures and building layouts in consistent regions indicated by the blue boxes, but differ substantially in fine-grained appearance in inconsistent regions indicated by the yellow boxes. We further use each synthetic view to retrieve the most similar real satellite image. Notably, retrieval results for the same location vary across synthetic views due to image-specific synthesis artifacts. This indicates that directly using synthetic views may cause the model to learn unreliable representations with artifacts and degrade retrieval performance.
Second, to address the unstable retrieval process and obtain high-confidence panorama-satellite pairs, existing synthesis-assisted methods mostly adopt strict sample mining strategies to prioritize precision over coverage. This restriction prevents the model from learning fine-grained details from real satellite images and limits its performance.

To address these limitations, we propose \textbf{RSGeo}, a two-stage reliability-guided framework for self-supervised CVGL. \textbf{In Stage-I Structure-Centric Training}, we aim to leverage stable spatial structures within synthetic views and their reliable panorama-synthesis correspondence to learn structure-centric cross-view representations. The Spatial Reliability Generator (SRG) operates on synthetic views. It predicts a spatial reliability map and emphasizes stable regions for each synthetic image. A complementary module, Cross-View Anchor Identifier (CVAI), instead applies to panoramas. It not only captures spatial layout of ground views, but also identifies both discriminative and view-consistent regions. Structure-Centric Training guides the model to focus on reliable and discriminative regions instead of local artifacts for better cross-view feature learning.

\textbf{During Stage-II Progressive Discriminant Learning}, real satellite images provide extensive reliable and fine-grained features that are essential for accurate localization. Thus, the objective of this stage is to enhance the structure-centric cross-view representations learned in the previous stage with reliable fine-grained discriminative details. Since unreliable self-generated supervision can reinforce model biases~\cite{yu2026stabilizing}, the High-Confidence Initialization module first mines a small set of reliable panorama-satellite pairs. As the model's retrieval ability becomes stronger, the Optimal Matching Expansion module is used to resolve conflicting matches and expand the training set for coverage and diversity. Curriculum Learning continuously introduces harder pairs as training proceeds. This progressive learning process balances pair coverage and precision, resulting in a generalizable and well-performing retrieval model. As demonstrated in Fig.~\ref{figure1} (b), RSGeo achieves superior retrieval performance over existing self-supervised CVGL approaches and remains comparable with supervised CVGL methods.

Our main contributions are summarized as follows.

\begin{itemize}
    \item We propose \textbf{RSGeo}, a two-stage self-supervised training framework that utilizes reliable evidence in different views and stages. Learning from coarse structure to fine details, it gradually establishes a reliable shared cross-view feature space.

    \item We introduce Structure-Centric Training, which emphasizes reliable regions in synthetic views, and Progressive Discriminant Learning that uses Optimal Matching Expansion to balance the quality and coverage of real panorama-satellite pseudo pairs.

    \item 
    We conduct extensive experiments on the CVACT and CVUSA datasets. RSGeo achieves the new state-of-the-art retrieval performance under the self-supervised paradigm and remains competitive with supervised training methods. Under cross-dataset generalization evaluation, RSGeo exceeds all supervised and self-supervised methods and achieves the best performance.
\end{itemize}

\section{Related Work}
\subsection{Self-Supervised Cross-View Geo-Localization}
Self-supervised CVGL learns a shared cross-view feature space from unpaired panoramas and real satellite images. Existing methods infer latent associations through EM-based adaptation~\cite{li2024learningcrossviewvisualgeolocalization}, exploit intra-view structures through clustering, memory banks, and instance--centroid alignment~\cite{Wang_Zhang_Fan_Liu_Chen_Deng_2025,chenPairedLabeledData2025}, or establish correspondences through graph search and heterogeneous graph filtering~\cite{xieSelfsupervisedCrossviewGraph2025,chenUniABGUnifiedAdversarial2025}. Another line constructs synthetic views through image synthesis or geometric projection to reduce the viewpoint gap~\cite{regmi2018crossviewimagesynthesisusing,Regmi_2019_ICCV,shore2024bevcvbirdseyeviewtransformcrossview,rs17223673}. However, existing approaches usually regard the entire synthetic view as equally reliable supervision. This assumption overlooks inconsistent reliability within synthetic views. Local artifacts can therefore impair initial representation learning.

\subsection{Robust Cross-View Geo-Localization}
Robust CVGL aims to preserve retrieval accuracy under viewpoint variation, distracting content, and imperfect correspondences. Supervised methods improve feature robustness through spatially aware aggregation, global correlation modeling, and object-centric reasoning~\cite{ShiSAFA2019,zhu2022transgeotransformerneedcrossview,
deuserSample4GeoHardNegative2023, zhang2026geolink}. VIGOR further introduces semi-positive satellite references and offset
estimation for better robustness~\cite{zhu2021vigorcrossviewimagegeolocalization}. Without paired annotations, UCVGL refines imperfect pseudo pairs with filtering and adaptive sampling~\cite{liUnleashingUnlabeledData2024}. Expectation-Maximization adaptation iteratively estimates latent associations, while UniABG improves pseudo-pair robustness through adversarial view bridging and graph-based correspondence calibration~\cite{
chenUniABGUnifiedAdversarial2025}. These self-supervised approaches mitigate geometric variation or correspondence errors. RSGeo instead improves robustness by addressing synthesizer-induced artifacts.

\begin{figure*}[!t]
    \centering 
    \includegraphics[width=1\textwidth]{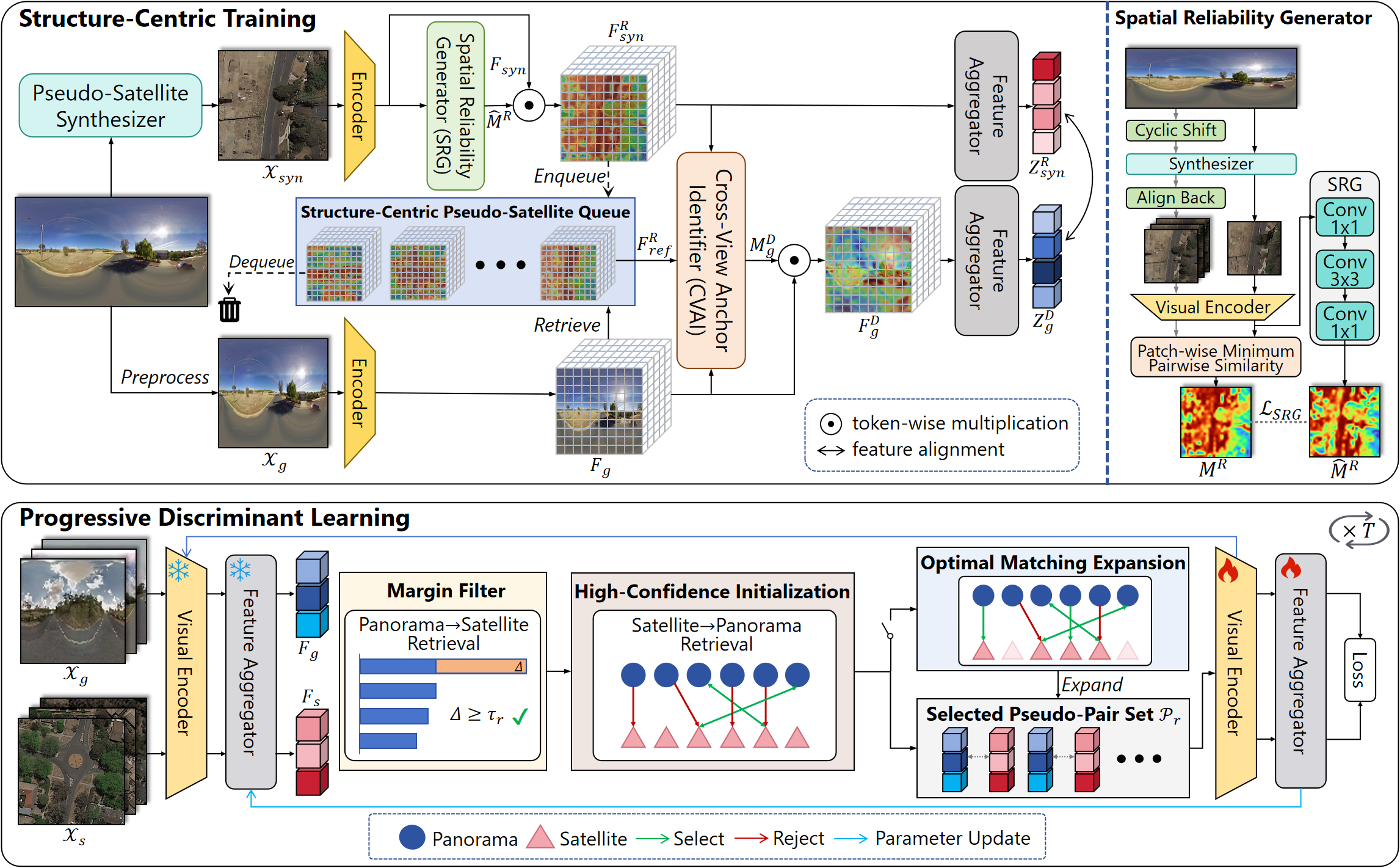}
    \caption{Overview of the RSGeo architecture. Structure-Centric Training exploits known correspondences with Cross-View Anchor Identifier (CVAI) and the stable spatial structure of synthetic views with Spatial Reliability Generator (SRG) for reliable training. Progressive Discriminant Learning then learns authentic place-specific characteristics from real imagery through high-confidence initialization, optimal matching expansion, and curriculum-based pair admission.}
    \label{figure2}
\end{figure*}

\section{Method}

\subsection{Problem Statement}
Let $\mathcal{X}_g=\{x_g^i\}_{i=1}^{N_g}$ and
$\mathcal{X}_s=\{x_s^j\}_{j=1}^{N_s}$ denote unpaired collections of ground
panoramas and geo-referenced satellite images, respectively, where $N_g$ and $N_s$ denote the numbers of panoramas and satellite images in the corresponding collections.
Synthesis-assisted methods additionally construct
$\mathcal{X}_{\mathrm{syn}}=\{x_{\mathrm{syn}}^i\}_{i=1}^{N_g}$, where each
$x_{\mathrm{syn}}^i$ is generated from $x_g^i$, making their correspondence
known by construction. Without panorama-satellite training pairs, the objective is to learn a shared feature space where cross-view images from the same location are more similar than images from different locations. RSGeo addresses this objective by
learning from visual content and cross-view correspondences that are
relatively reliable at each stage.

\subsection{Overview}
Fig.~\ref{figure2} illustrates the overall pipeline of RSGeo. The framework contains two training stages. \textbf{Structure-Centric Training} uses known panorama-synthesis correspondences to learn structure-centric cross-view representations. Within this stage, SRG emphasizes reliable coarse spatial structures in synthetic views, while CVAI identifies discriminative and view-consistent regions in panoramas. \textbf{Progressive Discriminant Learning} then mines panorama-satellite pairs and learns fine-grained discriminative features from real satellite images. At the start of Stage-II, High-Confidence Initialization prioritizes pair precision to establish reliable supervision and rapidly improve retrieval performance. As training proceeds, Optimal Matching Expansion balances pair coverage and pair precision, while Curriculum Learning progressively introduces harder panorama-satellite pairs throughout the stage. In the following sections, the detailed design of each stage is elaborated.

\subsection{Stage-I: Structure-Centric Training}

Following prior work, each panorama is converted into a
synthetic view using polar projection~\cite{yeCrossviewImageGeolocalization2025} and CycleGAN-based translation~\cite{liUnleashingUnlabeledData2024}. A view-shared visual encoder extracts
spatial features $F_g^i$ and $F_{\mathrm{syn}}^i$, which are then aggregated into
retrieval descriptors. In this stage, the panorama--synthesis correspondence is known by construction. However, local appearance in the synthetic view may contain artifacts. We therefore design two complementary reliability modules to preserve reliable evidence and suppress unreliable content. SRG identifies reliable coarse spatial structures in synthetic views, while CVAI uses the known panorama--synthesis correspondence to identify discriminative and view-consistent regions in panoramas.

\paragraph{Spatial Reliability Generator (SRG).}

Inspired by consistency-based uncertainty estimation~\cite{sun2026u2flowuncertaintyawareunsupervisedoptical}, we construct a spatial reliability map for a synthetic view from multiple panorama variants. For each panorama \(x_g^i\), we generate \(K-1\) additional views using random horizontal cyclic shifts. We then pass all \(K\) panoramas, including the original panorama, through the same synthesizer to obtain $K$ synthetic views. Since each orientation shift of a panorama induces a known rotation in the corresponding synthetic view, after we reverse these rotations and align all synthetic views back to a common orientation, the synthetic views share the same location, visual content, and orientation. Any remaining differences mainly reflect artifacts introduced by the synthesizer. We compute the feature similarity between corresponding regions across the aligned synthetic views and utilize this similarity as an estimate of the spatial reliability of each region.

Let $\widetilde{F}_{\mathrm{syn}}^{i,k}\in\mathbb{R}^{H\times W\times C}$ denote the aligned feature map of the $k$-th synthetic view. We define the spatial reliability target as the worst-case pairwise consistency across all variants.

\begin{equation}
M_i^{R}
=
\frac{1}{2}
\left(
1+
\min_{1\leq a<b\leq K}
\left\langle
\widetilde{F}_{\mathrm{syn}}^{i,a},
\widetilde{F}_{\mathrm{syn}}^{i,b}
\right\rangle_s
\right),
\end{equation}
where $\langle\cdot,\cdot\rangle_s$ computes the similarity between tokens at corresponding spatial positions and returns an $H\times W$ map. The minimum is taken element-wise over the similarity maps of all possible variant pairs, giving the lowest cross-variant similarity at each position. A spatial position receives a high reliability target only when it remains consistent across all synthetic views. In contrast, a low similarity in any variant pair reduces its target value.

Constructing $M_i^R$ during Structure-Centric Training would require $K$ synthesis operations for each panorama. This process introduces substantial training overhead. We therefore construct the spatial reliability targets $M^R$ offline and use them to pretrain a lightweight convolutional predictor $\mathcal{R}(\cdot)$. During pretraining, $\mathcal{R}(\cdot)$ receives the feature map of the synthetic view from the original panorama and predicts a spatial reliability map $\widehat{M}_i^{R}$ with the same resolution as the offline target $M_i^R$:
\begin{equation}
\widehat{M}_i^{R}
=
\mathcal{R}(F_{\mathrm{syn}}^i),
\qquad
\mathcal{L}_{\mathrm{SRG}}
=
\left\|
\widehat{M}_i^{R}-M_i^{R}
\right\|_1.
\end{equation}

The $\ell_1$ loss supervises the prediction at all spatial positions. After offline pretraining, SRG predicts $\widehat{M}_i^R$ from each single synthetic view and reweights its spatial tokens before feature aggregation. During Structure-Centric Training, SRG is further fine-tuned through the Stage-I retrieval objective.

\paragraph{Cross-View Anchor Identifier (CVAI).}

SRG prioritizes stable evidence within the synthetic view. To provide
complementary cross-view guidance, CVAI exploits the known correspondence to
identify ground-view evidence with stronger affinity to the paired synthetic
view than to a visually similar reference. The resulting relative-affinity
scores form a dense anchor map over the ground feature map.

Specifically, we maintain a FIFO queue $\mathcal{Q}$ containing historical
reliability-guided synthetic-view descriptors and their associated patch tokens.
For each panorama query, the queue entry with the highest global descriptor similarity among those derived from other panoramas is retrieved as the visually similar reference, and its reliability-weighted patch tokens are denoted by
$F_{\mathrm{ref}}^{i,R}$. The anchor map is defined as
\begin{equation}
M_i^{D}
=
\mathcal{N}
\left(
\mathcal{S}(F_g^i,F_{\mathrm{syn}}^{i,R})
-
\mathcal{S}(F_g^i,F_{\mathrm{ref}}^{i,R})
\right),
\end{equation}
where $\mathcal{S}(F_g^i,F)$ denotes the maximum similarity of each panorama token to any token in $F$, and $\mathcal{N}$ normalizes the resulting spatial scores. High values identify patches that are more strongly associated with the paired synthetic view than with the retrieved reference. The map therefore encodes pair-conditioned cross-view evidence within the panorama feature map without estimating explicit coordinate correspondences.

CVAI contains no trainable parameters. Its anchor map reweights the panorama
tokens during feature aggregation, and the resulting panorama descriptor is
aligned with the reliability-weighted synthetic-view descriptor. The
synthetic-view descriptor and its associated patch tokens are subsequently added
to $\mathcal{Q}$.

\begin{table*}[!t]
\centering
\footnotesize
\setlength{\tabcolsep}{1mm}
\begin{tabularx}{\textwidth}{L{2.25cm}c*{12}{>{\centering\arraybackslash}X}}
\toprule
\multicolumn{1}{l}{\multirow[c]{2}{*}{Method}}
& \multicolumn{1}{c}{\multirow[c]{2}{*}{GT ratio}}
& \multicolumn{4}{c}{CVUSA }
& \multicolumn{4}{c}{CVACT Val }
& \multicolumn{4}{c}{CVACT Test } \\
\cmidrule(lr){3-6}\cmidrule(lr){7-10}\cmidrule(lr){11-14}
& & R@1 & R@5 & R@10 & R@1\%
& R@1 & R@5 & R@10 & R@1\%
& R@1 & R@5 & R@10 & R@1\% \\
\midrule

SAFA 
	%GT ratio
	& 100\% 
	%CVUSA
	& 89.84 & 96.93 & 98.14 & 99.64 
	%CVACT Val
	& 81.03 & 92.80 & 94.84 & 98.17
	%CVACT Test
	& -- & -- & -- & -- \\

TransGeo
	%GT ratio
	& 100\% 
	%CVUSA
	&  94.08 & 98.36 & 99.04 & 99.77 
	%CVACT Val
	&  84.95 & 94.14 & 95.78 & 98.37
	%CVACT Test
	& -- & -- & -- & -- \\

Sample4Geo
    %GT ratio
	& 100\% 
	%CVUSA
	& 98.68 & 99.68 & 99.78 & 99.87
	%CVACT Val
	& 90.35 & 96.61 & 97.53 & 98.78 
	%CVACT Test
	& 71.51 & 92.42 & 94.45 & 98.70 \\

CV-Cities
	%GT ratio
	& 100\% 
	%CVUSA
	& 99.19 & 99.80 & -- & -- 
	%CVACT Val
	& 92.59 & 97.16 & -- & -- 
	%CVACT Test
	& 73.70 & 94.28 & -- & -- \\

SinGeo
	%GT ratio
	& 100\% 
	%CVUSA
	& 97.3 & -- & -- & 99.9 
	%CVACT Val
	& 87.1 & -- & -- & 96.9 
	%CVACT Test
	& 69.6 & -- & -- & 97.1 \\

Geo$^2$
	%GT ratio
	& 100\% 
	%CVUSA
	& 98.83 & 99.72 & 99.79 & 99.91 
	%CVACT Val
	& 94.36 & 97.41 & 97.97 & 99.05
	%CVACT Test
	& 75.08 & 94.89 & 95.77 & 99.01 \\

\midrule

UCVGL (small)
	%GT ratio
	& 0\% 
	%CVUSA
	& 87.90 & 95.86 & 97.51 & \textbf{99.63} 
	%CVACT Val
	& 82.96 & 92.96 & 94.43 & 97.37
	%CVACT Test
	& 58.85 & 84.27 & 88.16 & 97.45 \\
    
UCVGL (base)
	%GT ratio
	& 0\% 
	%CVUSA
	& 92.56 & \textbf{97.67} & \textbf{98.55} & 99.61 
	%CVACT Val
	& 84.58 & 93.95 & 95.29 & 97.59
	%CVACT Test
	& 60.53 & 86.35 & 89.77 & 97.52 \\
    
\textbf{RSGeo}
	%GT ratio
	& 0\% 
	%CVUSA
	& \textbf{94.16} & 97.37 & 97.90 & 99.08 
	%CVACT Val
	& \textbf{88.35} & \textbf{96.37} & \textbf{97.40} & \textbf{98.77} 
	%CVACT Test
	& \textbf{62.86} & \textbf{90.52} & \textbf{93.46} & \textbf{98.70} \\

\bottomrule
\end{tabularx}
\caption{In-domain performance (\%) comparison on CVUSA and CVACT. GT ratio denotes the percentage of ground-truth training pairs. Bold indicates the best result among methods using 0\% GT.}
\label{tab1}
\end{table*}

\subsection{Stage-II: Progressive Discriminant Learning}
Based on the structure-centric initialization, we use the initialized model to mine candidate correspondences between panoramas and real satellite images for continued training. Since Stage-II operates on real satellite images with uncertain mined correspondences, we retain only the initialized visual encoder and feature aggregator, while SRG and CVAI are used exclusively during Structure-Centric Training. We measure the confidence of each candidate using the retrieval margin, defined as the gap between the two highest satellite similarity scores for each panorama query. A large margin indicates a less ambiguous correspondence that is more likely to be correct. Such high-confidence pairs provide reliable supervision for learning place-specific visual characteristics. The margin threshold is then gradually lowered to admit harder and more diverse pairs. The threshold thus provides a natural mechanism for balancing pair precision and coverage.

\paragraph{High-Confidence Initialization.}

Pair precision takes priority over coverage in early rounds, since incorrect correspondences can introduce false-positive supervision before the model adapts to real satellite images. We therefore apply mutual matching to margin-qualified candidates, retaining a pair only when the candidate satellite also retrieves the originating panorama as its highest-ranked panorama image. This stringent criterion sacrifices coverage to produce a compact, high-confidence pair set. Using only these pairs as positive supervision in early rounds establishes a reliable basis for learning from real satellite imagery.

\paragraph{Optimal Matching Expansion.}
Once high-confidence pairs cover a predefined proportion of panorama queries, restricting training to mutual matches limits pair diversity. We therefore introduce Optimal Matching Expansion, which relaxes the mutual-matching constraint while retaining the margin criterion. Specifically, each margin-qualified panorama proposes only its top-1 satellite candidate. When multiple panoramas compete for the same satellite, we retain only the highest-scoring pair to enforce one-to-one matching, leaving the other panoramas unmatched. The resulting pair set broadens coverage and visual diversity while preserving margin-based confidence control.

\paragraph{Curriculum Learning.}
To progressively introduce harder training pairs, we employ Curriculum Learning throughout this stage. After each round, the updated model re-encodes all panoramas and satellite images and re-mines candidate pairs under a gradually decreasing margin threshold. Consequently, a broader range of lower-margin, more challenging correspondences becomes eligible for training as the threshold decreases across rounds.

\subsection{Training Objective}

Recent CVGL methods have successfully employed contrastive objectives to
learn discriminative cross-view representations~\cite{Wang_Zhang_Fan_Liu_Chen_Deng_2025,Chen_2026_CVPR}.
We therefore adopt the InfoNCE loss~\cite{oord2019representationlearningcontrastivepredictive} for descriptor alignment.
Given a batch of paired descriptors
$\{(Z_a^i,Z_b^i)\}_{i=1}^{B}$, where $B$ denotes the batch size,
the InfoNCE loss is defined as:
\begin{equation}
\mathcal{L}_{\mathrm{Info}}(Z_a,Z_b)
=
-\frac{1}{B}\sum_{i=1}^{B}
\log
\frac{\exp(s_{ii}/\tau)}
{\sum_{j=1}^{B}\exp(s_{ij}/\tau)},
\end{equation}
where $s_{ij}$ is the cosine similarity between $Z_a^i$ and $Z_b^j$,
and $\tau$ is the temperature. 
The Stage-I Structure-Centric Training and the Stage-II Progressive Discriminant Learning optimize Eqs.~\ref{5} and~\ref{6}, respectively.
\begin{equation}
\mathcal{L}_{1}
=
\mathcal{L}_{\mathrm{Info}}(Z_g,Z_{\mathrm{syn}}^R)
+
\lambda_{1}
\mathcal{L}_{\mathrm{Info}}(Z_g^D,Z_{\mathrm{syn}}^R),
\label{5}
\end{equation}

\begin{equation}
\mathcal{L}_{2}
=
\mathcal{L}_{\mathrm{Info}}(Z_g,Z_s),
\label{6}
\end{equation}
where $Z_g$ and $Z_g^D$ denote the standard and CVAI-guided panorama descriptors, respectively. $Z_{\mathrm{syn}}^R$ denotes the SRG-guided
synthetic-satellite descriptor, and $Z_s$ denotes the real-satellite descriptor.

\section{Experiment}

\subsection{Datasets and Evaluation Metrics}
We evaluate our method on two widely used panoramic CVGL benchmarks, CVUSA~\cite{CVUSA} and CVACT~\cite{CVACT}. Ground-truth correspondences are used exclusively for evaluation. Following prior work~\cite{zhu2023simpleeffectivegeneralnew}, we report R@1, R@5, R@10, and R@1\%, where R@$K$ measures the probability that the correct target is retrieved among the top-$K$ candidates. To assess the generalization of our method, we further evaluate RSGeo without target-domain fine-tuning under two cross-dataset settings including CVACT$\rightarrow$CVUSA and CVUSA$\rightarrow$CVACT.

\subsection{Implementation Details}

All experiments are implemented in PyTorch on two NVIDIA A800 GPUs. We use
DINOv3~\cite{simeoni2025dinov3} as the shared encoder and SuperVLAD~\cite{luSuperVLADCompact2024} as the feature aggregator, with
1,024-dimensional spatial features. Structure-Centric Training runs for 40
epochs using SGD~\cite{10.1007/978-3-7908-2604-3_16} with a batch size of 8. We set the initial learning rate to 
$8\times10^{-3}$ and $\lambda_{\mathrm{1}}$ to 0.25 for the CVAI-guided auxiliary retrieval loss. Progressive Discriminant
Learning runs for 40 mining rounds using AdamW~\cite{loshchilov2018decoupled} with a batch size of 32 and
an initial learning rate of $1\times10^{-4}$. The initial margin threshold $\tau_0$
is 0.055 for CVACT and 0.07 for CVUSA, and is cosine-decayed together with
the learning rate. Optimal Matching Expansion is activated when high-confidence pairs cover 40\% of the panorama queries. All real images are re-encoded and pairs re-mined each round. Additional settings are in the supplementary material.

\subsection{Comparison with State-of-the-art Methods}

We benchmark RSGeo against six representative supervised methods, including SAFA~\cite{ShiSAFA2019}, TransGeo~\cite{zhu2022transgeotransformerneedcrossview}, Sample4Geo~\cite{deuserSample4GeoHardNegative2023}, CV-Cities~\cite{huangCvcitiesAdvancingCrossview2024}, SinGeo~\cite{Chen_2026_CVPR}, and Geo$^2$~\cite{zhang2026geotextbf2geometryguidedcrossviewgeolocalization}. We also compare RSGeo with two configurations of the self-supervised method UCVGL~\cite{liUnleashingUnlabeledData2024}. Without using ground-truth training pairs, RSGeo achieves the best retrieval performance among self-supervised methods on CVUSA, CVACT Val, and CVACT Test. It improves R@1 over UCVGL (base) by 1.60, 3.77, and 2.33 percentage points on CVUSA, CVACT Val, and CVACT Test, respectively and outperforms UCVGL on all reported recall metrics for CVACT, demonstrating a global improvement in cross-view retrieval rankings. Despite using no ground-truth training pairs, RSGeo exceeds SAFA and TransGeo in R@1 on CVUSA and surpasses SAFA, TransGeo, and SinGeo in R@1 on CVACT Val. These results demonstrate strong self-supervised retrieval performance and competitiveness with several fully supervised methods.

\begin{table}[!t]
\centering
\footnotesize
\setlength{\tabcolsep}{1mm}
\begin{tabularx}{\columnwidth}{L{1.7cm}c*{4}{>{\centering\arraybackslash}X}}
\toprule
\multirow[c]{2}{*}{Method}
& \multirow[c]{2}{*}{GT ratio}
& \multicolumn{2}{c}{CVACT$\rightarrow$CVUSA}
& \multicolumn{2}{c}{CVUSA$\rightarrow$CVACT} \\
\cmidrule(lr){3-4}\cmidrule(lr){5-6}
& & R@1 & R@5 & R@1 & R@5 \\
\midrule
SAFA & 100\% & 21.45 & 36.55 & 30.40 & 52.93 \\
TransGeo & 100\% & 17.45 & 32.49 & 37.81 & 61.57 \\
Sample4Geo & 100\% & 21.05 & 36.24 & 29.00 & 51.59 \\
Geo$^2$ & 100\% & 55.14 & 73.58 & 63.17 & 82.53 \\
\midrule
UCVGL & 0\% & 14.52 & 28.97 & 38.94 & 57.72 \\
\textbf{RSGeo} & 0\% & \textbf{57.80} & \textbf{75.34} & \textbf{69.44} & \textbf{87.38} \\
\bottomrule
\end{tabularx}
\caption{Cross-dataset generalization without target-domain fine-tuning. Arrows denote training$\rightarrow$evaluation and results are expressed in terms of recall (\%).}
\label{tab:cross_dataset}
\end{table}

\paragraph{Cross-Dataset Generalization Evaluation.}
To evaluate the generalization of RSGeo, we compare it with state-of-the-art methods under two cross-dataset settings. In the first setting, we use CVACT for training and CVUSA for evaluation, while the second uses CVUSA for training and the CVACT validation split for evaluation. As shown in Tab.~\ref{tab:cross_dataset}, without specific cross-dataset training, RSGeo achieves SOTA performance across both settings on all four reported metrics, outperforming both supervised and self-supervised methods and demonstrating strong generalization to unseen data distributions. Notably, when trained on CVACT and evaluated on CVUSA, RSGeo achieves 57.80\% R@1 and 75.34\% R@5, exceeding the strongest supervised baseline Geo$^2$ by 2.66 and 1.76 percentage points and the self-supervised UCVGL by 43.28 and 46.37 points. When trained on CVUSA and evaluated on CVACT Val, RSGeo obtains 69.44\% R@1 and 87.38\% R@5, surpassing Geo$^2$ by 6.27 and 4.85 points and UCVGL by 30.50 and 29.66 points.

The large gains in both cross-dataset directions suggest that the learned representation depends less on source-specific appearance. Coarse spatial organization, including road topology and building arrangement, remains informative across geographic regions despite changes in color, texture, and imaging style. Learning these regularities first provides a transferable foundation that remains effective on an unseen dataset. Authentic visual characteristics introduced later preserve the specificity required to distinguish individual locations without anchoring the representation to synthesis artifacts. The transferred model can therefore exploit structural patterns shared across datasets while retaining fine-grained discrimination, providing a plausible explanation for the strong results in both directions.

\subsection{Ablation Studies and Sensitivity Analysis}
\paragraph{Ablation Study of Structure-Centric Training.}
Tab.~\ref{tab2} incrementally evaluates the contributions of SRG and CVAI to Structure-Centric Training. Adding SRG improves CVACT R@1 and R@5 by 0.71 and 0.74 points, respectively, and increases CVUSA R@1 by 0.17 points. These gains indicate that emphasizing reliable synthetic view structure provides a stronger initialization than uniform feature aggregation. Adding CVAI on top of SRG further improves all four metrics, with a notable 1.21-point gain in CVACT R@1. This consistent improvement shows that cross-view ground evidence provides information not captured by synthetic view reliability alone. Overall, the complete model improves R@1 over the baseline by 1.92 points on CVACT and 0.34 points on CVUSA, supporting the complementary roles of SRG and CVAI in Structure-Centric Training.

\begin{table}[!t]
\centering
\setlength{\tabcolsep}{4.3pt}
\footnotesize
\begin{tabularx}{\columnwidth}{>{\raggedright\arraybackslash}X*{4}{>{\centering\arraybackslash}X}}
\toprule
\multirow[c]{2}{*}{Ablation}
& \multicolumn{2}{c}{CVACT Val } 
& \multicolumn{2}{c}{CVUSA } \\
\cmidrule(lr){2-3}\cmidrule(lr){4-5}
& R@1 & R@5 & R@1 & R@5 \\
\midrule
% Module       CVACT_Val                     CVUSA 
Baseline         & 43.17 & 64.21       & 22.05 & \textbf{38.72} \\
+ SRG         & 43.88 & 64.95       & 22.22 & 38.43 \\
+ CVAI 
    & \textbf{45.09} & \textbf{65.51} & \textbf{22.39} & 38.59 \\
\bottomrule
\end{tabularx}
\caption{Ablation of SRG and CVAI in Structure-Centric Training. Results are expressed in terms of recall (\%).}
\label{tab2}
\end{table}

\begin{figure}[t]
    \centering
    \includegraphics[width=\columnwidth]{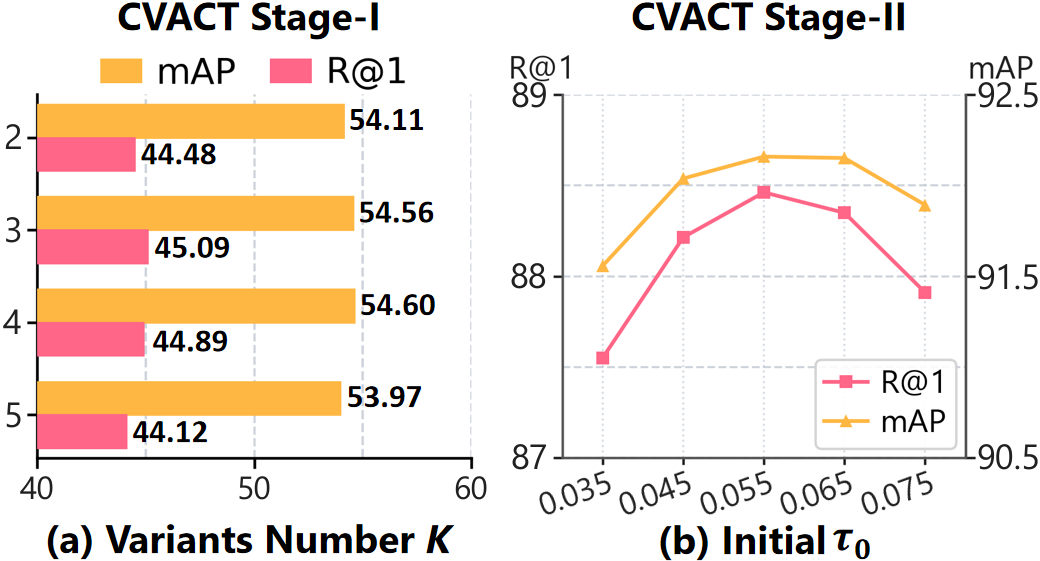}
    \caption{Sensitivity analysis of hyperparameters \(K\) and \(\tau_0\) for offline SRG pretraining and Progressive Discriminant Learning on CVACT, respectively.}
    \label{fig:sensitivity}
\end{figure}

\paragraph{Sensitivity Analysis.}
We investigate the sensitivity of the hyperparameter \(K\), which denotes the number of panorama variants used to generate the target masks for offline SRG pretraining. As shown in Fig.~\ref{fig:sensitivity}(a), we evaluate \(K \in \{2,3,4,5\}\) and report the retrieval performance after Structure-Centric Training. The performance first increases and then decreases as \(K\) grows from 2 to 5. At \(K=2\), limited evidence from only two variants may allow artifacts to remain in the target mask, while at \(K=5\), even a minor disturbance in one variant may cause reliable regions to be removed, thereby breaking the continuity of reliable spatial structures. In contrast, \(K=3\) and \(K=4\) achieve a better balance between artifact suppression and structure preservation. Since they produce comparable results, we choose \(K=3\) for its slightly higher R@1 and lower offline computation cost.

To evaluate the stability of RSGeo under different mining initializations, we also analyze the sensitivity of the initial margin threshold \(\tau_0\) for Progressive Discriminant Learning. As shown in Fig.~\ref{fig:sensitivity} (b), both R@1 and mAP first increase and then decrease as \(\tau_0\) varies from 0.035 to 0.075, with the best performance achieved at \(\tau_0=0.055\). A small threshold admits more panorama-satellite pairs but reduces pair precision. The resulting incorrect pairs may disrupt the transition from Structure-Centric Training to Progressive Discriminant Learning. In contrast, a large threshold admits too few pairs. The resulting low pair coverage narrows the training distribution and restricts later expansion toward harder pairs. An intermediate threshold balances pair coverage and pair precision, leading to the strongest retrieval performance.

\begin{figure}[!t]
    \centering
    \includegraphics[width=\columnwidth]{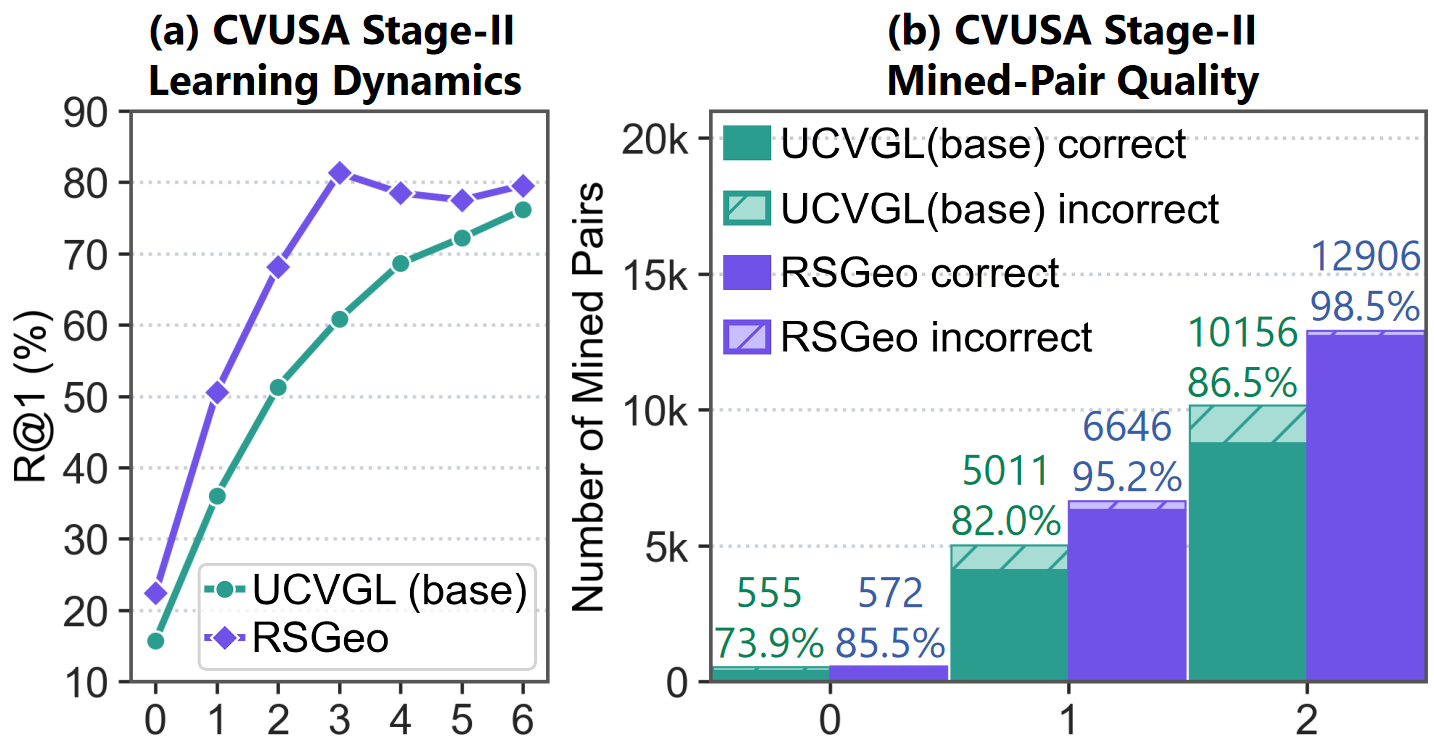}
    \caption{Learning dynamics and mined panorama-satellite pair quality of RSGeo and UCVGL during the early rounds of Stage-II on the CVUSA dataset. The horizontal axes indicate training epochs.}
    \label{fig:quality}
\end{figure}

\subsection{Analysis of Reliability-Guided Strategy}
\paragraph{Mined-Pair Quality and Learning Dynamics.} 
To illustrate the effectiveness of Structure-Centric Training and Progressive Discriminant Learning, we compare RSGeo with UCVGL during the early rounds of Stage-II and report the learning dynamics and mined-pair quality in  Fig.~\ref{fig:quality}. As shown in Fig.~\ref{fig:quality}(a), RSGeo starts Stage-II on CVUSA with a higher R@1 than UCVGL, indicating that Structure-Centric Training provides a stronger initialization for subsequent learning from real satellite images. Under similar initial pair coverage, RSGeo achieves 85.49\% pair precision, compared with 73.87\% for UCVGL, suggesting that the RSGeo cross-view feature space contains less information specific to synthetic views and preserves more features shared by synthetic views and real satellite images. By Epoch 2, RSGeo further extends its lead in retrieval performance and mines more pairs with higher precision. These results show that a reliable Stage-I initialization accelerates learning from real satellite images and maintains reliable supervision during pair expansion.

Notably, our method exhibits a temporary performance decline at Epoch 4. At this point, RSGeo completes High-Confidence Initialization and shifts its focus from optimizing pair precision to balancing pair coverage and precision through Optimal Matching Expansion. This expansion introduces more uncertain panorama-satellite pairs and changes the training distribution, leading to a temporary performance drop. However, RSGeo quickly adapts to the larger training set and recovers from the decline. The two panels together demonstrate the complementary roles of the two stages. Structure-Centric Training provides a reliable initialization. Progressive Discriminant Learning then benefits from this initialization and achieves better retrieval performance.

\begin{figure}[!t]
    \centering
    \includegraphics[width=\columnwidth]{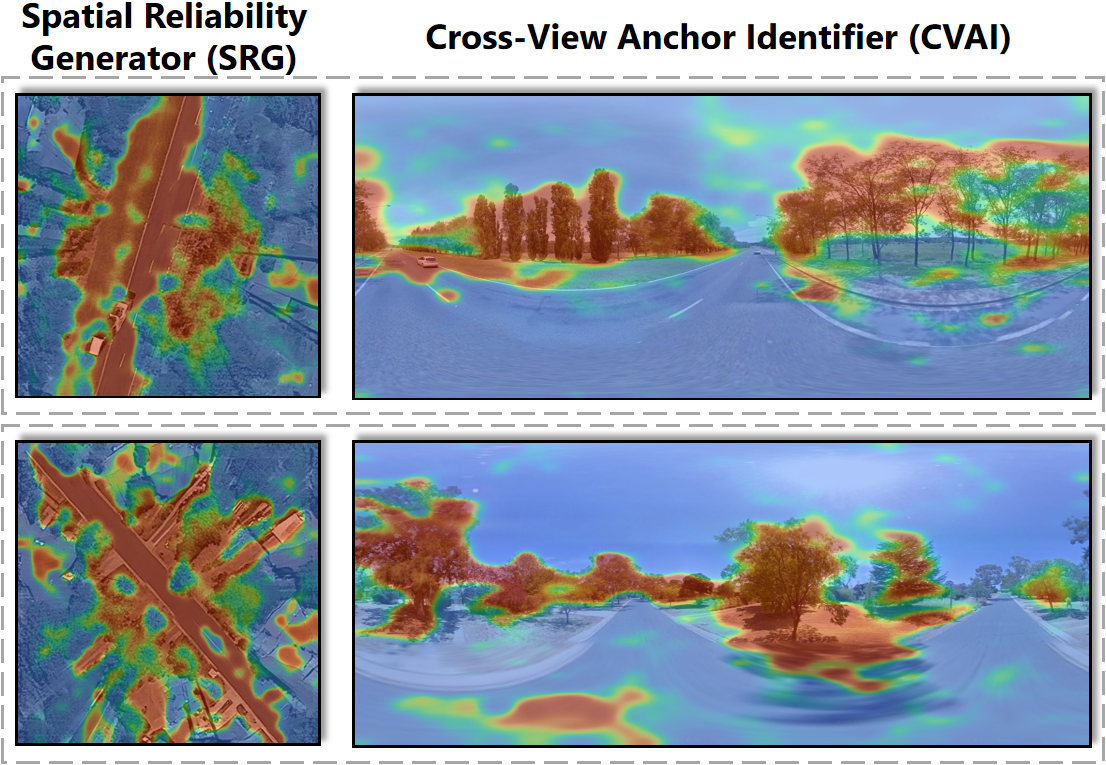}
    \caption{Heatmap visualizations of the Spatial Reliability Generator (SRG) on synthetic views and the Cross-View Anchor Identifier (CVAI) on panoramas.}
    \label{fig:visualization}
\end{figure}

\paragraph{Visualization.}
To demonstrate the spatial regions emphasized during Structure-Centric Training, we visualize the heatmaps produced by SRG and CVAI in Fig.~\ref{fig:visualization}. SRG highlights reliable coarse spatial structures in synthetic views, while CVAI responds strongly to discriminative and view-consistent regions in panoramas. In addition, CVAI downweights distant regions because they fall outside the geographic coverage of the synthetic view and provide limited information for cross-view retrieval.

\section{Conclusion}
In this work, we address the overlooked problem of inconsistent reliability within synthetic views in synthesis-assisted self-supervised cross-view geo-localization. We propose RSGeo, a reliability-guided framework with two training stages. Structure-Centric Training initializes cross-view representations from reliable coarse spatial structures in synthetic views and view-consistent regions in panoramas. Progressive Discriminant Learning then enriches these representations with fine-grained discriminative features from real satellite images. Extensive experiments on CVACT and CVUSA demonstrate that RSGeo achieves state-of-the-art performance among self-supervised methods. Cross-dataset generalization experiments further validate the effectiveness of our strategy that learns reliable structures before fine-grained discriminative features.

\section*{Acknowledgments}
This work was supported in part by the “1+1+1 CUHK-CUHK(SZ)-GDSTC Joint Collaboration Fund under Grant 2025A0505000079”.

\bibliography{aaai2027,supplement/RSGeo-supplement}


\clearpage
% Adapted from the original RSGeo supplementary material.
\appendix
\setcounter{secnumdepth}{2}
\setcounter{figure}{0}
\setcounter{table}{0}
\setcounter{equation}{0}
\renewcommand{\thefigure}{S\arabic{figure}}
\renewcommand{\thetable}{S\arabic{table}}
\renewcommand{\theequation}{S\arabic{equation}}
\newcolumntype{P}[1]{>{\centering\arraybackslash}p{#1}}
\newcommand{\method}{RSGeo}
\newcommand{\zscore}{\operatorname{zscore}}
\newcommand{\clipop}{\operatorname{clip}}

\noindent\textbf{Appendix Outline.}
This is the supplementary material for \method{}. Section~A provides the
architectural and algorithm details. Section~B reports the complete
experimental settings and dataset details. Section~C presents additional
experiments and results. Section~D provides qualitative visualizations.
Section~E discusses the significance, limitations, and future development of
Reliability-Guided Self-Supervised Geo-Localization.

\section{Additional Method Details}
\label{sec:supp-method}
\subsection{Visual Encoder}

\method{} uses a view-shared DINOv3-L/16 encoder pretrained by self-supervised
learning on LVD-1689M~\cite{simeoni2025dinov3}. DINOv3-L/16 is a
300M-parameter Vision Transformer with a patch size of 16, 24 Transformer
blocks, a token dimension of 1,024, and 16 attention heads. The feed-forward
network in each block expands the token dimension to 4,096. Axial rotary
position embeddings encode spatial coordinates. Four register tokens and one
class token are appended to the patch sequence.

An input image is resized to \(448\times448\), which produces \(28\times28\)
patches. We discard the class token and register tokens, and reshape the 784
patch tokens from the final block into a
\(1{,}024\times28\times28\) feature map. Preliminary runs with all 24
Transformer blocks trainable degraded DINOv3's transferable visual
representations and reduced retrieval performance. We therefore freeze the
patch embedding layer and the first 20 blocks while optimizing the final four
blocks for cross-view retrieval. This partial fine-tuning preserves the
general visual structure learned from large-scale pretraining while allowing
the later semantic features to adapt to the panorama and satellite domains.

\subsection{Synthetic View Synthesis}
\label{sec:supp-synthetic-view-synthesis}

Synthetic view synthesis contains a panorama-to-BEV projection and a
BEV-to-synthetic-view translation.

\paragraph{Panorama-to-BEV projection.}
We use the mapping released with
UCVGL~\cite{liUnleashingUnlabeledData2024}. Let \(H_g\) and \(W_g\) denote the
panorama size, and let \(H_b\) and \(W_b\) denote the square BEV size. Panorama
and BEV pixels are indexed by \((u_g,v_g)\) and \((u_b,v_b)\), respectively.
Both images use standard pixel coordinates. The origin is at the upper-left
corner, with \(u\) increasing rightward and \(v\) increasing downward. We
define the BEV-centered coordinates \((x_b,y_b)\) relative to the image center
\((W_b/2,H_b/2)\). In this coordinate system, \(x_b\) increases upward and
\(y_b\) increases leftward. The radius \(\rho_b\) measures the distance from
the BEV center, and \(\phi\) denotes the azimuth. The angle \(\theta\) maps the
BEV radius to a panorama row and increases from the center toward the boundary.
The projection angle \(\alpha_b\) determines the pixel scale \(s_b\). A larger
\(\alpha_b\) moves the sampled rows closer to the panorama midpoint.

The horizontal coordinate of a panorama pixel determines its direction around
the BEV center. Its vertical coordinate determines its radial distance from
the center. UCVGL uses the lower half of the panorama. Pixels at the bottom
are placed near the BEV center. Pixels higher in the lower half are placed
progressively farther from the center. It visits each BEV pixel and samples the
corresponding panorama pixel.

For a BEV pixel \((u_b,v_b)\), the centered coordinates and radial distance are
\begin{equation}
\begin{aligned}
x_b&=H_b/2-v_b,
&y_b&=W_b/2-u_b,\\
\rho_b&=\sqrt{x_b^2+y_b^2}.
\end{aligned}
\label{eq:supp-bev-polar-position}
\end{equation}
The pixel scale is
\begin{equation}
s_b=\frac{W_b}{2\tan(\alpha_b/2)}.
\label{eq:supp-bev-scale}
\end{equation}
The scale \(s_b\) controls the change in panorama row as the BEV radius
increases. The azimuth and intermediate angle are
\begin{equation}
\phi=\operatorname{atan2}(y_b,x_b)+\pi,
\qquad
\theta=\operatorname{atan2}(\rho_b,s_b).
\label{eq:supp-bev-angles}
\end{equation}
The corresponding panorama sampling position is
\begin{equation}
u_g=W_g\left(1-\frac{\phi}{2\pi}\right),
\qquad
v_g=H_g\left(1-\frac{\theta}{\pi}\right).
\label{eq:supp-bev-sampling}
\end{equation}
Equation~\eqref{eq:supp-bev-sampling} samples \(v_g\) between \(0.5H_g\) and
\(H_g\), which covers the lower half of the panorama. A larger \(\rho_b\) moves
\(v_g\) closer to \(0.5H_g\). Bilinear sampling at \((u_g,v_g)\) produces the
BEV image. The panorama
horizontal coordinate and \(\phi\) encode the same azimuth, while the panorama
vertical coordinate and \(\rho_b=s_b\tan\theta\) encode the same radial
distance. The released projection uses a \(1{,}200\times1{,}200\) output and an
angular span of \(170^\circ\) for CVACT. It uses a \(750\times750\) output and
an angular span of \(175^\circ\) for CVUSA. An incomplete CVUSA panorama is
vertically padded to a height of \(W_g/2\) before projection.

The projection maintains panorama azimuth and maps the lower half of the
panorama to a radial top-down layout. Roads and other ground structures become
closer to their geometry in satellite images. The mapping assumes a ground
plane. It cannot recover building height or content hidden from the panorama.
Such regions appear stretched or empty after projection.

\paragraph{BEV-to-synthetic-view translation.}
We use the dataset-specific CycleGAN synthesizer released with
UCVGL~\cite{liUnleashingUnlabeledData2024} to reduce this remaining imaging
gap. CycleGAN learns from unpaired projected BEV images and real satellite
images~\cite{zhuUnpairedImagetoimageTranslation2017}. Each synthesizer begins
with a \(7\times7\) convolution with 64 channels. Two convolutions with stride
2 increase the channel dimensions to 128 and 256. Nine
256-channel residual blocks process the compact feature map. Two
transposed-convolution layers restore the spatial resolution, and a final
\(7\times7\) convolution with a Tanh activation produces the synthetic view.
The network uses instance normalization and no dropout. A single
synthesizer contains 11.38M parameters. The two synthesizers and two
70-by-70 PatchGAN discriminators used during training contain 28.29M
parameters in total.

Synthesizer training resizes each image to \(360\times360\) and takes a random
\(320\times320\) crop. It uses unpaired batches of size 1, Adam with a
learning rate of \(2\times10^{-4}\) and \(\beta_1=0.5\), a least-squares GAN
objective, cycle-consistency weights of 10, an identity multiplier of 0.5,
and a history buffer of 50 synthetic views. UCVGL reports 50 training
epochs. We directly use its released BEV-to-satellite synthesizer for offline
synthetic view synthesis. The synthesizer remains frozen throughout \method{}
training. Its output is resized to \(448\times448\) by the retrieval data loader.

\subsection{Feature Aggregator}

The final patch map is aggregated by SuperVLAD~\cite{luSuperVLADCompact2024}.
We follow its configuration with 16 output clusters and one ghost cluster. Each
\(\ell_2\)-normalized patch receives a soft assignment over the 17 clusters.
The ghost cluster absorbs patches that do not provide stable place evidence
and is removed from the output. The accumulated vectors of the remaining 16
clusters are independently normalized, concatenated, and normalized again.
This produces a 16,384-dimensional retrieval descriptor.

SuperVLAD retains several modes of local evidence instead of collapsing all
patches into one average. This property is useful for cross-view retrieval
because roads, buildings, vegetation, and artifacts can coexist in
one image. The Spatial Reliability Generator (SRG) uses a three-layer
convolutional neural network (CNN) to predict a reliability score for each
synthetic-view patch. SRG and CVAI provide scalar patch weights during feature
aggregation. These weights adjust the contribution of individual spatial
locations to the final retrieval descriptor.

\subsection{Spatial Reliability Generator}
\label{sec:supp-srg}

\paragraph{Offline reliability target and predictor pretraining.}
For each training panorama, we retain the original azimuth and sample two
horizontal cyclic shifts. All three variants are projected and synthesized.
We rotate the three outputs to the same orientation and take the largest
centered square within their shared valid region. We crop each aligned
variant to this square and resize the crops to \(448\times448\). We extract
DINOv3 layer 4 features from the resized crops,
subtract the channel mean estimated from the official training split, and
normalize every patch vector. The offline target is the minimum of the three
pairwise cosine similarities after applying \((s+1)/2\) to each similarity
\(s\).

During offline pretraining, the predictor receives the layer 4 map from
the cropped and resized unshifted view paired with its spatially aligned
target. The 1,024-channel input is on a
\(28\times28\) grid. The three-layer predictor uses a \(1\times1\) convolution with 256 output
channels, GroupNorm with 32 groups, GELU, and Dropout2d of 0.1. A
\(3\times3\) convolution preserves 256 channels and is followed by GroupNorm
and GELU. A final \(1\times1\) convolution and sigmoid produce one score per
patch. Pretraining minimizes the mean Smooth L1 loss over the target map. The
split and optimization settings are reported in Sec.~\ref{sec:supp-settings}.

\paragraph{SRG in Structure-Centric Training.}
During Stage I, SRG operates on full-image features from the current
synthetic view and predicts a reliability map aligned with its feature grid.
Each predicted score is divided by the training
split mean and clipped to \([0.5,1.5]\). The CVACT mean is 0.60. These
values weight synthetic view patches during SuperVLAD aggregation. The predictor is frozen through epoch 10
and unfrozen at epoch 11. It then receives only the retrieval objective without
an additional mask loss. Stage-II retains the trained encoder and aggregator
without using SRG.

\subsection{Cross-View Anchor Identifier}
\label{sec:supp-cvai}

CVAI maintains a synchronized FIFO queue containing descriptors and
reliability-weighted patch tokens from synthetic views in previous
mini-batches. For each panorama in the current mini-batch, CVAI searches the
existing queue for the most similar synthetic view with a different panorama
identifier. The paired synthetic view of the current sample is inserted only
after this search. This order prevents the known paired view from being selected
as the competing reference for the same panorama. Compared with a search
restricted to the current mini-batch, the queue provides a broader and more
persistent set of competing references.

The paired synthetic view and the competing queue entry provide two patch-support
maps for the panorama feature grid. Their difference is standardized with a
standard-deviation floor of \(10^{-6}\). The panorama weight is
\begin{equation}
w^D
=
\clipop\!\left(
1+\alpha\,\zscore(M^D),
w_{\min},
w_{\max}
\right),
\label{eq:supp-cvai-weight}
\end{equation}
where \(\alpha=0.25\), \(w_{\min}=0.5\), and \(w_{\max}=1.5\). The resulting
weight modulates panorama patches during feature aggregation.
Standardization makes the weighting scale less sensitive to each image, while
clipping prevents a few patches from dominating the descriptor. The auxiliary
descriptor compares each panorama region against the paired synthetic view and
the competing reference. It emphasizes regions that align more closely with
the paired view. These regions provide reliable cross-view correspondences and
help distinguish visually similar locations.

\subsection{Progressive Discriminant Learning}
\label{sec:supp-pdl}

Every Stage-II round extracts fresh descriptors for the complete panorama and
satellite pools. The selected pair set is rebuilt from these descriptors and
remains fixed during the subsequent optimization round. Pairs from earlier
rounds are not accumulated. Optimal Matching Expansion operates only on the
retained Top-1 edge of each qualified query. When a satellite receives multiple panorama proposals, only the highest-scoring pair is retained for one-to-one matching. The remaining panoramas stay unmatched without falling back to Top-2 candidates.

The threshold and learning rate use the same cosine factor
\begin{equation}
\eta_r
=
\frac{1+\cos\!\left(\pi(r-1)/R\right)}{2},
\label{eq:supp-stage2-schedule}
\end{equation}
where \(R\) denotes the total number of learning rounds and \(r\) denotes the current number of the learning round. At round \(r\), the threshold is \(\tau_r=\tau_0\eta_r\), and the learning
rate is \(\mathrm{lr}_r=\mathrm{lr}_0\eta_r\).
The strict or expansion rule is selected again from the current coverage. The
shared cosine factor lowers the confidence threshold while reducing the update
size. Later rounds can therefore admit harder panorama-satellite pairs with
smaller parameter updates.

\subsection{Training and Inference}
\label{sec:supp-train-infer}

\paragraph{Stage-I training.}
Each training sample contains a panorama and its paired synthetic view. Both
images pass through the shared DINOv3 encoder and SuperVLAD aggregator to
produce retrieval descriptors. SRG adjusts the patch contributions only on the
synthetic branch. A symmetric InfoNCE objective pulls the matched
panorama-synthetic descriptor pair together and uses nonmatching combinations
within the mini-batch as negatives. This direct two-branch retrieval objective
is used from the first epoch. After the queue warmup at epoch 6, CVAI adds an
auxiliary InfoNCE term between its reweighted panorama descriptor and the
paired synthetic descriptor. Both objectives update the shared encoder and
aggregator. The SRG predictor remains frozen during the first 10 epochs and is
updated from epoch 11 through the retrieval objectives.

\paragraph{Stage-II training.}
Stage-II loads only the trained encoder and SuperVLAD aggregator. SRG, CVAI,
the synthesizer, and the queue are not used. The selected panorama-satellite
pairs provide positive supervision. Unselected queries do not
receive an artificial positive target. During expansion in the CVACT run
reported in Table~\ref{tab1}, unmatched panoramas were randomly paired with
unused satellite images with replacement and assigned to a dummy class in
the cross-entropy loss. When the selected set is small, its
pairs are cycled across optimizer steps. Every mini-batch keeps
correspondences unique so repeated pairs do not become in-batch negatives of
one another.

\paragraph{Inference.}
The final panorama query and each satellite gallery image independently pass
through the trained DINOv3 encoder and SuperVLAD aggregator. Retrieval ranks
\(\ell_2\)-normalized descriptors by cosine similarity. Inference does not
require synthetic view synthesis, SRG, CVAI, the queue, pair mining, or a
separate reranking stage. The training-only modules are used to shape the shared encoder
and aggregator.

\section{Experimental Settings and Datasets}
\label{sec:supp-settings-data}

\subsection{Complete Training Details}
\label{sec:supp-settings}

\paragraph{SRG pretraining.}
Each dataset uses a separate SRG predictor trained only on its official
training split. No predictor, feature cache, or SRG target is shared between
CVACT and CVUSA. The \(K=3\) predictor for CVACT uses 35,531 official training
identities. A fixed
split assigns 31,978 identities to fitting and 3,553 to internal validation,
with no overlap with the official validation set. The three-layer predictor is
trained for 40 epochs with AdamW, a learning rate of \(10^{-3}\), weight decay
\(10^{-4}\), batch size 32, and random seed 20260619. Training uses two NVIDIA
A800 GPUs. The epoch-40 checkpoint is retained for Stage-I.

\paragraph{Stage-I.}
The default model uses DINOv3-L/16 and SuperVLAD with 16 clusters. The first 20
of 24 backbone blocks are frozen. Training is configured for 40 epochs with
SGD, an initial learning rate of \(8\times10^{-3}\), zero momentum, zero weight
  decay, and a cosine schedule with 0.2 warmup epochs. The pair batch size is 8,
  and the evaluation batch size is 16. Seven workers load the training data.
  We use random seed 1 and two NVIDIA A800 GPUs. The input
resolution is \(448\times448\).

SRG uses three synthetic view variants and DINOv3 hidden-state layer 4 for its
offline targets. Its predictor is unfrozen at epoch 11. CVAI starts at epoch 6
with a queue length of 1,024. The spatial weight strength and auxiliary loss
weight are both 0.25. CVAI weights are clipped to \([0.5,1.5]\), and queue
retrieval excludes entries from the current panorama.

\paragraph{Stage-II.}
Progressive Discriminant Learning runs for 40 rounds with AdamW, an initial
learning rate of \(1\times10^{-4}\), default momentum coefficients
\((0.9,0.999)\), and weight decay \(0.01\). The pair batch size is 32.
Descriptor mining and evaluation use batch sizes 96 and 32. The initial margin
is 0.055 on CVACT and 0.070 on CVUSA. Both the margin and learning rate follow
Eq.~\eqref{eq:supp-stage2-schedule}. The bidirectional InfoNCE loss uses label
smoothing of 0.1. Random seed 1 is used with four data workers, and two NVIDIA
A800 GPUs are retained.

\paragraph{Data augmentation and reporting.}
A joint horizontal flip is applied to each panorama-satellite pair
with probability 0.5. A separate draw with probability 0.5 rotates the
satellite image by \(90\), \(180\), or \(270\) degrees and circularly shifts
the panorama by the corresponding angle. Unless stated otherwise, we report single-run results. All retrieval evaluations independently encode panorama queries and
satellite gallery images,
convert the descriptors to FP32, apply \(\ell_2\) normalization, and perform
exact cosine ranking without reranking, test-time augmentation, or ensembling.

\subsection{Datasets and Evaluation Protocol}
\label{sec:supp-datasets}

We select CVUSA and CVACT because their data directly match our task setting.
Both provide paired $360^\circ$ ground-level panoramas and overhead satellite
images. These modalities support retrieval from a panorama query to a satellite
gallery. They are also widely used large-scale benchmarks in panoramic
CVGL~\cite{CVUSA,CVACT,liUnleashingUnlabeledData2024}. Their established splits
and recall protocol enable direct comparison with prior methods.

\paragraph{CVUSA.}
CVUSA was built from locations distributed across the United
States~\cite{CVUSA,CVUSAAligned}. The aligned benchmark subset contains 35,532
panorama-satellite pairs for training and 8,884 pairs for evaluation. Many
samples in this subset come from rural and suburban areas, while urban scenes
are also present~\cite{CVUSAAligned,liUnleashingUnlabeledData2024}. This
distribution gives roads, vegetation, and low-density development a prominent
role in the visible scene structure. Compared with CVACT, its nationwide
sampling provides broader variation in landscape, regional appearance, and
environmental context.

\paragraph{CVACT.}
CVACT was collected in Canberra, Australia, and densely covers about 300 square
miles~\cite{CVACT}. It contains 35,532 official training pairs, 8,884 validation
pairs, and a city-scale test set with 92,802 panorama queries. The collection
remains within one metropolitan area, and many pairs were captured close to one
another. Nearby candidates can therefore share similar road layouts and
surrounding structures. This dense sampling produces recurring city-scale
patterns and requires fine-grained discrimination among geographically close
locations. Compared with CVUSA, CVACT has a narrower geographic range but a
denser local retrieval problem. The training pipeline retains 35,531 valid
CVACT identities. Pair mining uses only these training images and never reads
validation or test identities.

Together, CVUSA evaluates robustness across geographically dispersed
environments, while CVACT evaluates discrimination in densely sampled
neighboring areas.

Ground-truth identities are not available to pair selection or optimization.
They are used for retrieval evaluation and for post-hoc analysis after a
selected pair set has been frozen. We report R@1, R@5, R@10, and R@1\%.
R@\(K\) is the percentage of queries whose correct satellite appears among
the first \(K\) retrieved candidates.

\paragraph{Cross-dataset evaluation.}
We train on CVACT and evaluate on the CVUSA test split, or train on CVUSA
and evaluate on the CVACT validation split. Each direction uses the released
UCVGL CycleGAN checkpoint trained on the source dataset for synthesis.
Offline SRG pretraining and both stages of retrieval training also use
only source-domain images. We keep the retrieval model fixed when
encoding queries and gallery images from the target domain.

\section{Additional Experiments and Results}
\label{sec:supp-additional-results}

\subsection{Robustness to Limited Fields of View}
\label{sec:supp-fov}

Table~\ref{tab:supp-fov} reports retrieval performance under randomly oriented
panoramas with a horizontal field of view of \(180^\circ\) or \(90^\circ\).

\begin{table}[!htbp]
\centering
{\small
\setlength{\tabcolsep}{2.5pt}
\begin{tabularx}{\columnwidth}{@{}ll*{4}{>{\centering\arraybackslash}X}@{}}
\toprule
\multirow[c]{2}{*}[-2.1pt]{Set}
& \multirow[c]{2}{*}[-2.1pt]{Metric}
& \multicolumn{2}{c}{FoV \(180^\circ\)}
& \multicolumn{2}{c}{FoV \(90^\circ\)} \\
\cmidrule(lr){3-4}\cmidrule(l){5-6}
& & UCVGL & \method{} & UCVGL & \method{} \\
\midrule
\multirow{4}{*}{CVACT}
& R@1 & 8.07 & \textbf{15.48} & 4.24 & \textbf{4.73} \\
& R@5 & 12.54 & \textbf{34.24} & 8.53 & \textbf{14.10} \\
& R@10 & 14.55 & \textbf{43.44} & 10.56 & \textbf{20.36} \\
& R@1\% & 24.63 & \textbf{74.81} & 21.09 & \textbf{51.34} \\
\midrule
\multirow{4}{*}{CVUSA}
& R@1 & 6.51 & \textbf{18.21} & 1.60 & \textbf{6.10} \\
& R@5 & 11.00 & \textbf{35.15} & 4.72 & \textbf{15.93} \\
& R@10 & 13.28 & \textbf{43.61} & 6.54 & \textbf{22.78} \\
& R@1\% & 24.30 & \textbf{72.10} & 16.61 & \textbf{51.91} \\
\bottomrule
\end{tabularx}
}
\caption{Random-orientation FoV robustness on CVACT validation and CVUSA test.
results are expressed in terms of recall (\%).}
\label{tab:supp-fov}
\end{table}

Reducing the field of view consistently lowers the recall of \method{}. A
limited panorama retains fewer features for reliable cross-view matching. It
also removes some discriminative and view-consistent ground regions emphasized
by CVAI during Stage-I training. The query descriptor receives less support
from the learned structured representation, which weakens retrieval.

Despite this decline, \method{} outperforms UCVGL for every dataset, field of
view, and recall metric, with substantial gains in most settings. This
consistent advantage shows that reliability-guided structured learning
preserves more useful cross-view evidence and generalizes better to incomplete
panoramas.

\subsection{Queue Length Sensitivity}
\label{sec:supp-queue}

The queue length controls the candidate history available to CVAI. All rows
use DINOv3-L/16, SuperVLAD, the \(K=3\) SRG predictor, and the same Stage-I
training budget. Runtime is averaged over the common queue active interval
from epochs 6 to 31 under the same hardware and batch configuration.

\begin{table}[!htbp]
\centering
{\small
\setlength{\tabcolsep}{2pt}
\begin{tabularx}{\columnwidth}{>{\centering\arraybackslash}X*{2}{>{\centering\arraybackslash}p{.09\columnwidth}}cc}
\toprule
\multirow[c]{2}{*}[-2.1pt]{Queue length}
& \multicolumn{2}{c}{CVACT Val}
& \multicolumn{2}{c}{Training overhead} \\
\cmidrule(lr){2-3}\cmidrule(lr){4-5}
& R@1 & R@5 & CPU FIFO (GiB) & Epoch time (min) \\
\midrule
512 & 44.16 & 65.21 & 1.56 & 13.91 \\
1024 & 45.09 & \textbf{65.51} & 3.13 & 14.35 \\
2048 & \textbf{45.18} & 65.09 & 6.25 & 15.09 \\
\bottomrule
\end{tabularx}
}
\caption{Sensitivity to the CVAI queue length after Stage-I training.
results are expressed in terms of recall (\%). Training time is
averaged over epochs 6 to 31 on two NVIDIA A800 GPUs.}
\label{tab:supp-queue}
\end{table}

R@1 rises from 44.16 with 512 entries to 45.09 with 1,024 and 45.18 with 2,048.
This trend shows that a longer candidate history strengthens the competing
references used by CVAI. The CPU FIFO memory grows from 1.56 GiB with 512
entries to 6.25 GiB with 2,048 entries. The mean epoch time also increases
from 13.91 to 15.09 minutes, which corresponds to an 8.47\% increase.
Increasing the capacity from 512 to 1,024 raises R@1 by 0.93 points. A queue
of 1,024 entries then remains only 0.09 points below 2,048 while requiring less
memory and training time. We therefore select 1,024 as a balanced choice between
retrieval accuracy and training cost.

\subsection{Computational Overhead}
\label{sec:supp-cost}

Base uses DINOv3-L/16 and SuperVLAD without SRG or CVAI. All comparisons within
a stage share hardware and batch settings. Stage-I training time is reported
per epoch, and Stage-II matching time is reported per round. SRG, CVAI, and OME
are used only during training. Inference uses DINOv3-L/16 and SuperVLAD without
extra parameters, memory, or computation.

\paragraph{Stage-I overhead.}
Table~\ref{tab:supp-cost} reports all combinations of SRG and CVAI. The SRG column
counts all instantiated predictor parameters, although the predictor remains
frozen until epoch 11. CVAI introduces no model parameters because it constructs
the guidance signal from stored descriptors and patch tokens. The full
configuration increases the parameter count by 0.18\% and the mean epoch time
by 20.00\%. Relative to CVAI alone, adding SRG changes the mean epoch time by
1.36 seconds. The two measured epoch time costs of SRG and CVAI individually are therefore not additive under the
shared execution path.

\begin{table}[!htbp]
\centering
{\small
\setlength{\tabcolsep}{2.2pt}
\begin{tabularx}{\columnwidth}{@{}>{\raggedright\arraybackslash}Xrrrr@{}}
\toprule
Metric & Base & SRG & CVAI & Full \\
\midrule
Total params (M) & 468.83 & 469.69 & 468.83 & 469.69 \\
Added params (M) & 0 & 0.85 & 0 & 0.85 \\
Param. increase & 0\% & 0.18\% & 0\% & 0.18\% \\
Time per epoch (s) & 779.54 & 809.16 & 934.07 & 935.43 \\
Added time (s) & 0 & 29.62 & 154.53 & 155.89 \\
Time increase & 0\% & 3.80\% & 19.82\% & 20.00\% \\
\bottomrule
\end{tabularx}
}
\caption{Stage-I parameter and training-time overhead. SRG and CVAI denote Base
with the indicated module, while Full uses both modules. All increases are
measured relative to Base. Times are mean wall clock seconds per epoch under
the same configuration with two NVIDIA A800 GPUs and a pair batch size of 8.}
\label{tab:supp-cost}
\end{table}

The CVAI queue has a separate host-memory cost. A full queue with 1,024 entries
stores FP32 satellite descriptors and \(1{,}024\times28\times28\) patch tokens.
With 16 SuperVLAD clusters and 1,024 feature channels, the token maps occupy
3.06~GiB and the global descriptors occupy 0.06~GiB. The nominal persistent
queue storage is therefore 3.13~GiB. This value excludes sample identifiers
and transient transfer buffers, and it is not counted as a model parameter.

\paragraph{Stage-II matching overhead.}
Table~\ref{tab:supp-cost-ome} reports the additional matching cost introduced
by Optimal Matching Expansion during each Stage-II mining round. Optimal Matching Expansion adds no trainable parameters. This operation increases a complete round by only 0.006\% on average and
0.011\% at maximum. The overhead is therefore negligible
relative to descriptor extraction, similarity computation, and selected-pair
optimization. Optimal Matching Expansion does not materially change the computational budget of
Stage-II training.

\begin{table}[!htbp]
\centering
{\small
\setlength{\tabcolsep}{4.0pt}
\begin{tabularx}{\columnwidth}{@{}>{\raggedright\arraybackslash}Xr@{}}
\toprule
Statistic & Value \\
\midrule
Added parameters & 0 \\
Mean time per round & 124.0 ms \\
Median time per round & 97.9 ms \\
Maximum time per round & 218.6 ms \\
Mean complete-round increase & 0.006\% \\
Maximum single-round increase & 0.011\% \\
\bottomrule
\end{tabularx}
}
\caption{Stage-II matching overhead introduced by OME. Timing isolates the
assignment step and excludes descriptor extraction, similarity computation,
Top-1 and Top-2 retrieval, and selected-pair optimization.}
\label{tab:supp-cost-ome}
\end{table}

\subsection{Stage-I Backbone Ablation}
\label{sec:supp-backbone-ablation}

Table~\ref{tab:supp-stage1-backbone} compares DINOv3-B/16 and DINOv3-L/16
while fixing SuperVLAD and all other Stage-I settings. Retrieval is evaluated
immediately after Stage-I on the CVACT validation set. DINOv3-L/16 substantially
outperforms the base variant. Its greater representation capacity preserves
more transferable spatial structure under the large appearance gap between
panoramas and satellite images. This advantage enables SRG and CVAI to form a
stronger initial cross-view representation for subsequent pair mining.

\begin{table}[!htbp]
\centering
\begin{tabularx}{\columnwidth}{@{}>{\raggedright\arraybackslash}X>{\centering\arraybackslash}p{.36\columnwidth}@{}}
\toprule
Backbone & CVACT Val R@1 \\
\midrule
DINOv3-B/16 & 38.15 \\
DINOv3-L/16 & \textbf{45.09} \\
\bottomrule
\end{tabularx}
\caption{Stage-I backbone ablation on CVACT validation. SuperVLAD and all
other training settings are fixed. results are expressed in terms of recall (\%).}
\label{tab:supp-stage1-backbone}
\end{table}

\subsection{Stage-I Aggregator Ablation}
\label{sec:supp-aggregator-ablation}

Table~\ref{tab:supp-stage1-aggregator} compares average pooling, MixVPR~\cite{alibey2023mixvprfeaturemixingvisual}, and
SuperVLAD with DINOv3-L/16 fixed. SuperVLAD achieves the strongest Stage-I
retrieval performance. This result suggests that cluster-wise residual
aggregation better preserves the heterogeneous local structures emphasized by
reliability-guided weighting. Average pooling blends all regions into a single
global mean, which weakens distinctive local evidence. MixVPR models global
feature interactions, but its mixing is less directly aligned with the
region-specific reliability cues used during Stage-I. SuperVLAD therefore
provides a more discriminative initialization for Stage-II pair mining.

\begin{table}[!htbp]
\centering
\begin{tabularx}{\columnwidth}{@{}>{\raggedright\arraybackslash}X>{\centering\arraybackslash}p{.36\columnwidth}@{}}
\toprule
Aggregator & CVACT Val R@1 \\
\midrule
MixVPR & 43.80 \\
Average pooling & 44.16 \\
SuperVLAD & \textbf{45.09} \\
\bottomrule
\end{tabularx}
\caption{Stage-I aggregator ablation on CVACT validation. The DINOv3-L/16
backbone and all other training settings are fixed. results are expressed in terms of recall (\%).}
\label{tab:supp-stage1-aggregator}
\end{table}

\subsection{UCVGL Encoder and Aggregator Comparison}
\label{sec:supp-ucvgl-encoder}

We adapt UCVGL~\cite{liUnleashingUnlabeledData2024} to DINOv3-L and
SuperVLAD by fine-tuning the last four DINO layers and SuperVLAD on CVUSA.
We retain the UCVGL training strategy and use the same cross-dataset protocol
for both configurations. We train on CVUSA and evaluate on the CVACT validation
split. Table~\ref{tab:supp-ucvgl-encoder}
compares encoder and aggregator configurations for UCVGL and RSGeo.
The adaptation increases cross-dataset R@1 by 3.99 percentage points.
However, in-domain R@1 decreases from 92.56\% to 82.74\%.
With DINOv3-L and SuperVLAD, UCVGL achieves lower R@1 than RSGeo in both settings.

\begin{table}[!htbp]
\centering
\footnotesize
\setlength{\tabcolsep}{3pt}
\begin{tabularx}{\columnwidth}{@{}l>{\centering\arraybackslash}Xc@{}}
\toprule
Configuration & CVUSA & Cross-dataset \\
\midrule
UCVGL (ConvNeXt-B + SAFA) & 92.56 & 38.94 \\
UCVGL (DINOv3-L + SuperVLAD) & 82.74 & 42.93 \\
RSGeo & \textbf{94.16} & \textbf{69.44} \\
\bottomrule
\end{tabularx}
\caption{Comparison of UCVGL configurations with RSGeo on CVUSA and in
cross-dataset evaluation from CVUSA to CVACT. Results are R@1 (\%).}
\label{tab:supp-ucvgl-encoder}
\end{table}

\subsection{Full Stage I Component Ablations}
\label{sec:supp-stage1-components}

Table~\ref{tab:supp-stage1-cvai-seeds} presents the full Stage I component ablation results.
It reports one run on CVACT and the mean and standard deviation across
three seeds on CVUSA. The combined model achieves the highest R@1 in
this set of runs.

\begin{table}[!htbp]
\centering
\footnotesize
\begin{tabularx}{\columnwidth}{@{}>{\raggedright\arraybackslash}Xcc@{}}
\toprule
Setting & CVACT R@1 & CVUSA R@1 \\
\midrule
Baseline & 43.17 & \(21.90\pm0.15\) \\
SRG & 43.88 & \(21.96\pm0.23\) \\
CVAI & 43.31 & \(22.01\pm0.03\) \\
SRG + CVAI & \textbf{45.00} & \(\mathbf{22.20}\pm0.17\) \\
\bottomrule
\end{tabularx}
\caption{Stage I component ablations with R@1 (\%) on CVACT and CVUSA.
CVUSA results are means and standard deviations across three seeds.}
\label{tab:supp-stage1-cvai-seeds}
\end{table}

\subsection{Downstream Effects of Stage I Initialization}
\label{sec:supp-stage1-downstream}

We carry each Stage I initialization through the same Stage II training
procedure on CVUSA. Table~\ref{tab:supp-stage1-downstream} reports retrieval
R@1 after the first epoch and at the end of Stage II. It also reports the
precision and coverage of the initial mined pairs. The full model increases
final R@1 from 91.95\% to 94.16\% and initial coverage from 1.29\% to 1.59\%
relative to the baseline.

\begin{table}[!htbp]
\centering
\footnotesize
\setlength{\tabcolsep}{1mm}
\begin{tabularx}{\columnwidth}{@{}>{\raggedright\arraybackslash}X*{4}{>{\centering\arraybackslash}p{.16\columnwidth}}}
\toprule
\multirow[c]{2}{*}[-2.1pt]{Stage I setting}
& \multicolumn{2}{c}{Retrieval R@1}
& \multicolumn{2}{c}{Initial mined pairs} \\
\cmidrule(lr){2-3}\cmidrule(lr){4-5}
& Epoch 1 & Final & Precision & Coverage \\
\midrule
Baseline & 44.38 & 91.95 & \textbf{89.30} & 1.29 \\
SRG & 44.96 & 92.94 & 89.23 & 1.28 \\
CVAI & 46.92 & 93.74 & 88.67 & 1.57 \\
SRG + CVAI & \textbf{48.81} & \textbf{94.16} & 88.52 & \textbf{1.59} \\
\bottomrule
\end{tabularx}
\caption{Downstream effects of Stage I initialization on CVUSA.
All metrics are percentages.}
\label{tab:supp-stage1-downstream}
\end{table}

\subsection{Stage II Component Ablations}
\label{sec:supp-stage2-rebuttal}

Table~\ref{tab:supp-stage2-rebuttal} reports CVUSA retrieval after removing
each Stage II component in turn. Removing Optimal Matching Expansion reduces
R@1 from 94.16\% to 90.67\%. Removing Curriculum Learning or High-Confidence
Initialization causes larger drops in this experiment.

\begin{table}[!htbp]
\centering
\footnotesize
\begin{tabularx}{\columnwidth}{@{}>{\raggedright\arraybackslash}Xcc@{}}
\toprule
Stage II setting & R@1 & R@1\% \\
\midrule
w/o High-Confidence Initialization & 54.18 & 84.64 \\
w/o Curriculum Learning & 58.87 & 93.03 \\
w/o Optimal Matching Expansion & 90.67 & 96.43 \\
\midrule
Full model & \textbf{94.16} & \textbf{99.08} \\
\bottomrule
\end{tabularx}
\caption{Stage II component ablations on CVUSA. All metrics are percentages.}
\label{tab:supp-stage2-rebuttal}
\end{table}

\subsection{Evaluation of SRG}
\label{sec:supp-srg-patch-analysis}

To assess whether the consistency criterion used by SRG identifies patches
closer to real satellite imagery despite the possibility of recurring synthesis
artifacts, we sample 1,000 CVACT patches from each of the reliable and unreliable
groups defined by synthesis consistency. We then compare each patch with its
corresponding real satellite region covering the same geographic extent.
The mean DINOv3-L similarity is 0.465 for reliable patches and 0.375
for unreliable patches, a relative difference of 24.0\%. An auxiliary
GPT6-Astra assessment yields scores of 2.77 and 1.02 out of 4, respectively.
Both evaluations support using feature consistency in SRG to identify more
reliable regions.

\section{Qualitative Results and Visualizations}
\label{sec:supp-qualitative}

This section extends the qualitative analysis in the main paper. We first
provide additional SRG and CVAI responses and then test the transfer of the
offline-pretrained SRG to real satellite images. We next separate
three failure sources. They arise from benchmark ambiguity, failures in
synthetic view synthesis, and ambiguous coarse structures. The final
visualization examines positional bias in cross-view patch correspondence.

\begin{figure*}[!t]
\centering
\includegraphics[width=0.93\textwidth]{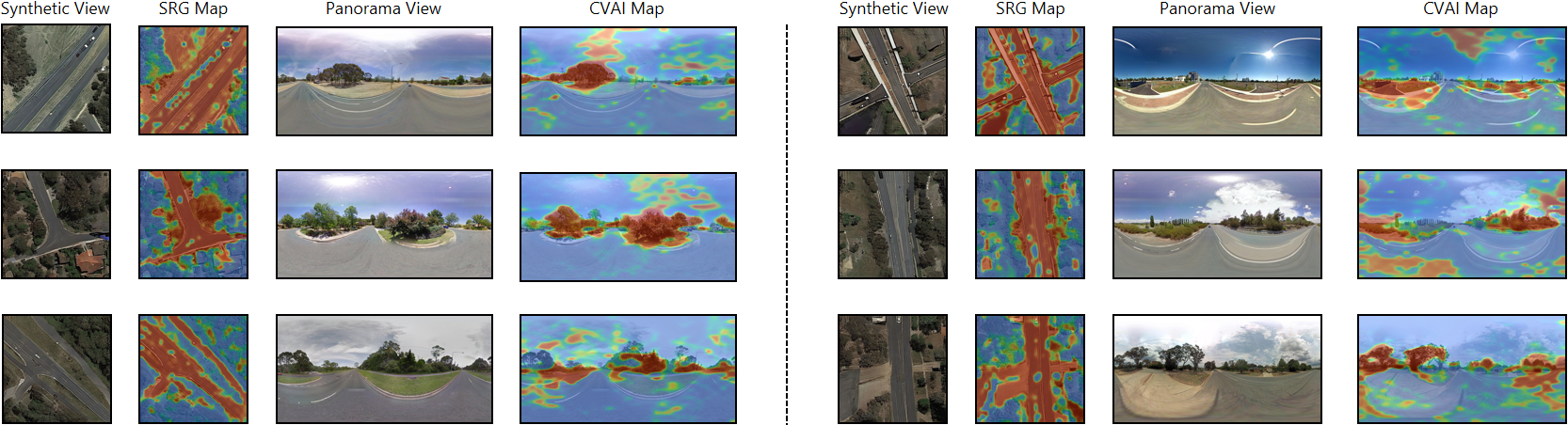}
\caption{Additional SRG and CVAI responses after Structure-Centric Training.
Each group presents a synthetic view, its spatial reliability map, the paired
panorama, and its CVAI weight map. Warm colors denote larger spatial weights.
SRG emphasizes stable roads and building layouts. CVAI favors discriminative
and view-consistent panorama regions supported by the paired synthetic view.}
\label{fig:supp-srg-cvai}
\end{figure*}

\begin{figure*}[!t]
\centering
\includegraphics[width=0.93\textwidth]{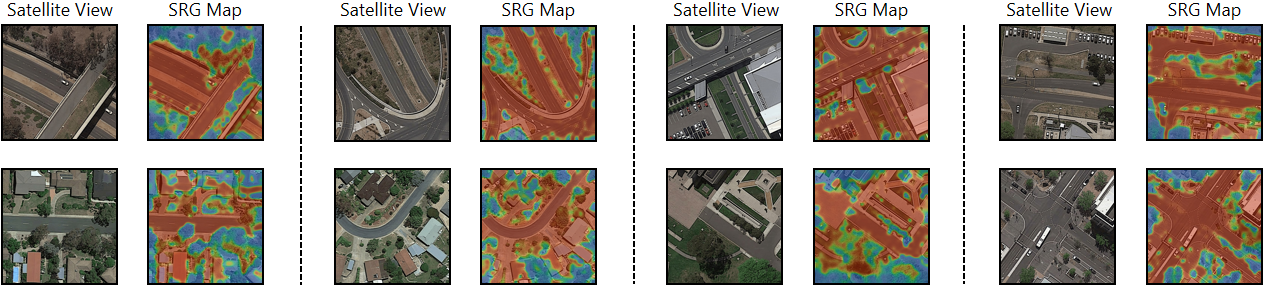}
\caption{Out-of-domain SRG responses on real satellite images. The
offline-pretrained predictor is applied directly to DINOv3 features without
adaptation. Warm colors indicate larger predicted reliability. Roads, building
footprints, and structural boundaries receive stronger responses than
irregular vegetation in these examples.}
\label{fig:supp-srg-real-satellite}
\end{figure*}

\subsection{Additional SRG and CVAI Responses}
\label{sec:supp-srg-cvai-visual}

Figure~\ref{fig:supp-srg-cvai} provides additional examples from
Structure-Centric Training. SRG assigns high spatial reliability to roads,
building footprints, and their boundaries in the synthetic views. It assigns
lower weights to artifacts and irregular surrounding textures. CVAI
identifies discriminative and view-consistent regions in the panorama by
comparing the paired synthetic view with the queue reference. The two response
patterns are complementary. SRG estimates reliability in the synthetic view,
while CVAI identifies localization evidence in the panorama.

\subsection{Out-of-Domain Structural Response of SRG}
\label{sec:supp-srg-real-satellite}

The offline SRG target is constructed from consistency across independent
synthetic view variants. This construction can raise a concern that SRG only
learns patterns that remain stable under one synthesizer. We examine this concern by
passing DINOv3 features from real satellite images directly through the
offline-pretrained SRG predictor. The predictor receives no adaptation to real
satellite images in this diagnostic.

Figure~\ref{fig:supp-srg-real-satellite} shows that the predictor still
assigns high weights to road geometry, building footprints, and structural
boundaries. Dense vegetation and irregular tree canopies generally receive
lower weights. Real satellite images are outside the SRG pretraining domain,
so this result is a qualitative transfer test rather than a pixel-level
accuracy evaluation. The consistent structural responses support that SRG
captures a transferable structure prior instead of relying only on
synthesizer-specific stability.

\begin{figure*}[!t]
\centering
\includegraphics[width=0.73\textwidth,height=0.78\textheight,keepaspectratio]{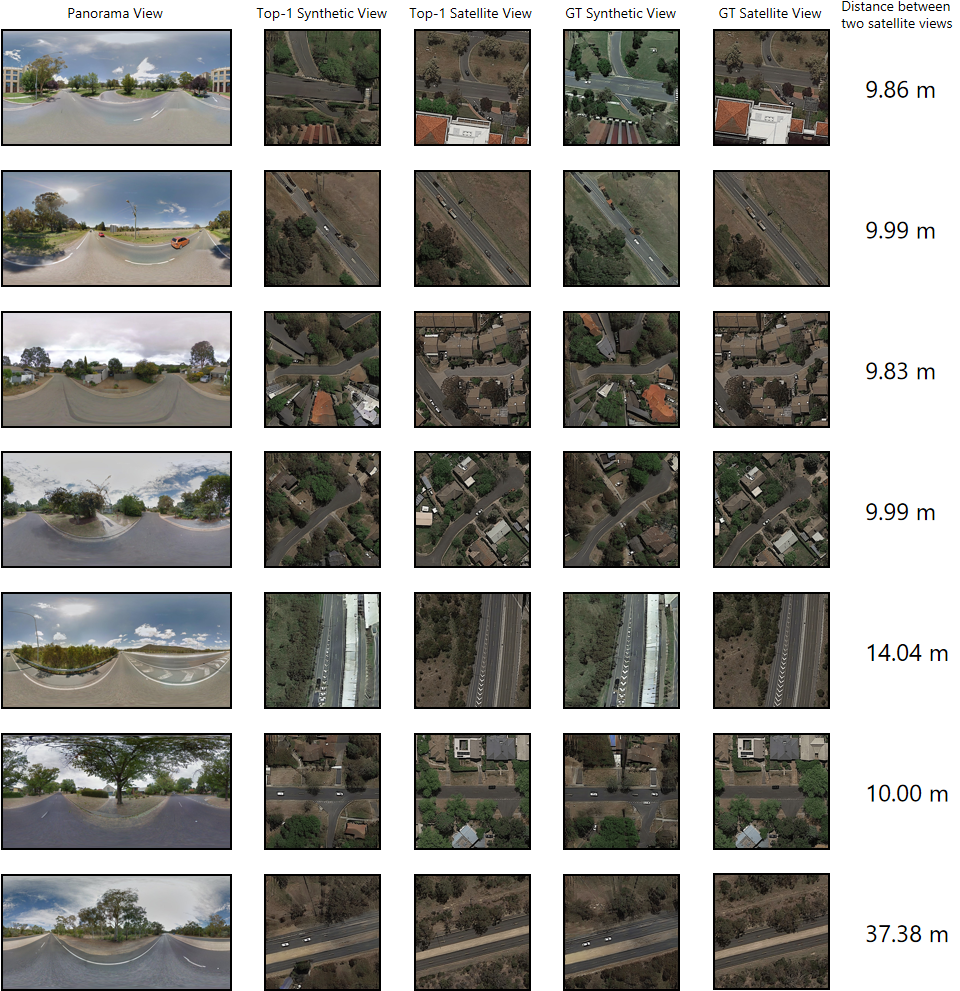}
\caption{Failures caused by near-duplicate satellite references. Each row
shows the panorama, the Top-1 synthetic view and real satellite image, the
paired synthetic view and ground-truth real satellite image, and the distance
between the two satellite centers. The two references retain nearly identical
visual content.}
\label{fig:supp-failure-near-duplicate}
\end{figure*}

\begin{figure*}[p]
\centering
\includegraphics[width=0.72\textwidth,height=0.78\textheight,keepaspectratio]{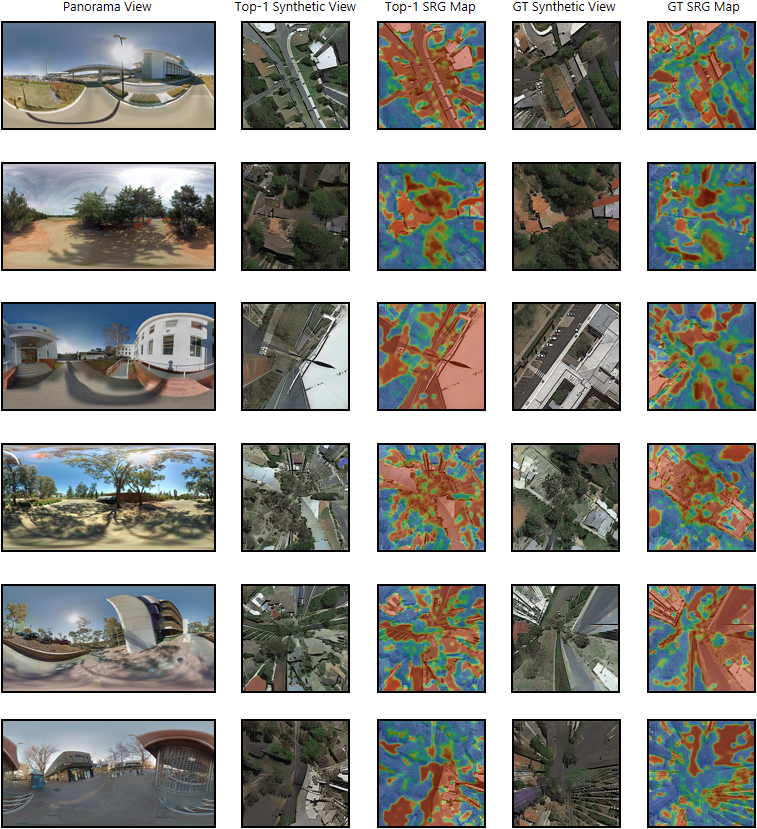}
\caption{Failures associated with synthetic view synthesis in structurally
complex scenes. Each row shows the panorama, the Top-1 synthetic view and its
spatial reliability map, and the paired synthetic view and its spatial
reliability map. Severe artifacts remove the coarse spatial layout.}
\label{fig:supp-failure-synthesis}
\par\medskip
\includegraphics[width=0.88\textwidth]{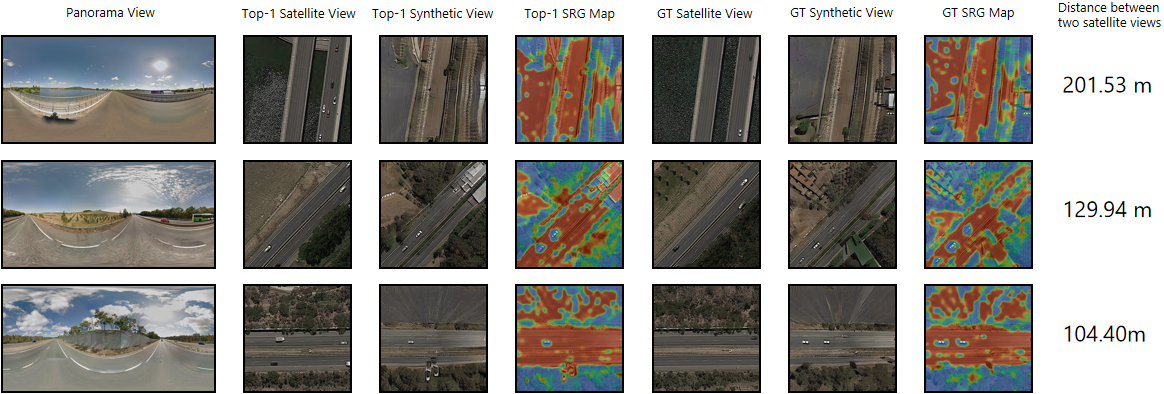}
\caption{Failures caused by similar coarse structures at different locations.
Each row shows the panorama, the Top-1 and ground-truth real satellite images,
their synthetic views and spatial reliability maps, and the distance between
the satellite centers. The highlighted highway layouts are reliable but not
unique.}
\label{fig:supp-failure-structure}
\end{figure*}

\subsection{Failure Case Analysis}
\label{sec:supp-failure-visual}

The three failure sets have different sources.
Figure~\ref{fig:supp-failure-near-duplicate} shows near-duplicate satellite
references whose centers are only 9.83 to 37.38 meters apart. Their image
footprints retain substantial overlap. The benchmark accepts only the paired
center, although the retrieved Top-1 tile can describe nearly identical visual
content. The paired reference ranks second in every example, with only a small
similarity gap from the Top-1 result. These cases mainly expose an evaluation
ambiguity rather than a clear localization error. Confidence filtering and one
to one matching can reject uncertain pairs, but they cannot separate references
when the observation provides no distinctive evidence.

Figure~\ref{fig:supp-failure-synthesis} shows structurally complex scenes in
which synthesis artifacts remove roads and building layouts. Distant satellite
regions can also fall outside the synthetic view's geographic coverage. SRG can
reduce the contribution of unreliable patches, but it cannot reconstruct
missing geometry. Consistency across synthetic variants does not guarantee
geometric correctness because a stable artifact may repeat across variants.
The resulting correspondence provides weak structural evidence for Stage-I and
can destabilize later real satellite ranking.

Figure~\ref{fig:supp-failure-structure} presents a different failure mode. The
highway layouts remain reliable but are not unique to one location. Similar
layouts receive similar SRG responses and remain difficult to separate without
distinctive appearance cues. CVAI reduces this ambiguity by comparing support
against a queue reference, but the result depends on the available competing
sample. Stage-II adds authentic appearance details after a correct pair is
mined, but it cannot fully correct a confident wrong pair.

\section{Discussion}
\label{sec:supp-discussion}

\subsection{Significance of Reliability-Guided Self-Supervised Geo-Localization}

The central challenge in Self-Supervised CVGL is not only the absence of paired
annotations. The available supervision also changes its failure mode across
data sources and training stages. A synthetic view provides a known
panorama--synthesis correspondence, but its evidence is spatially inconsistent.
Real satellite images provide the appearance details needed to learn
fine-grained discriminative features. Their correspondences to unlabeled
panoramas remain uncertain. Treating either source as uniformly reliable passes
a different form of noise into the shared cross-view feature space.

RSGeo separates these two reliability levels. Structure-Centric Training
controls regional evidence within known panorama--synthesis correspondences.
Progressive Discriminant Learning controls pair-level evidence during learning
from real satellite images. The two stages assign a precise role to each data
source. Synthetic views support structure-centric cross-view representations.
Mined panorama-satellite pairs support fine-grained discriminative features.
The resulting coarse-to-fine process demonstrates the need for reliability
modeling before progressive panorama-satellite pair expansion. This design
also preserves a practical deployment property. SRG, CVAI, the synthesizer,
the queues, and pair mining are removed after training. Inference retains the
clean DINOv3 and SuperVLAD retrieval path.

The SRG probe on real satellite images in Figure~\ref{fig:supp-srg-real-satellite}
provides additional evidence for this interpretation. A predictor trained from
consistency across synthetic view variants transfers its response to roads and
buildings in real satellite images. This observation does not establish
pixel-level correctness,
but it indicates that the learned signal extends beyond one synthesizer's
appearance. Together with the Stage-I ablations and cross-dataset
generalization results, the probe supports stable coarse spatial structures
as a useful self-supervised bridge between views.

\subsection{Future Directions}

The failure cases suggest two practical directions. The first compares outputs
from several synthesizers and retains regions that remain stable across
generation models. Geometric agreement and semantic verification can further
distinguish consistent spatial structure from model-specific artifacts. The
second introduces a vision-language model to extract complementary
discriminative cues from panoramas and satellite candidates. These cues are
encoded as prompt-derived features rather than free-form text descriptions.
They summarize geographically informative attributes such as road
configuration, building arrangement, land-cover context, and salient
landmarks. Cross-view agreement between these prompt features provides an
auxiliary compatibility signal alongside visual similarity. This signal can
improve pair selection when different locations share similar local structures
but differ in their broader semantic context. The vision-language model serves
only as a training-time teacher, and its guidance is distilled into the visual
encoder. Both directions are restricted to training and preserve the existing
inference architecture.

\end{document}